\documentclass[lettersize,journal]{IEEEtran}
\usepackage{array}
\usepackage[caption=false,font=normalsize,labelfont=sf,textfont=sf]{subfig}
\usepackage{textcomp}
\usepackage{stfloats}
\usepackage{url}
\usepackage{verbatim}
\usepackage{graphicx}
\def\BibTeX{{\rm B\kern-.05em{\sc i\kern-.025em b}\kern-.08em
    T\kern-.1667em\lower.7ex\hbox{E}\kern-.125emX}}
\usepackage{balance}
\usepackage{cite}  
\usepackage{amsmath,amssymb,amsfonts}
\usepackage{algorithmic}
\usepackage{algorithm}
\usepackage{graphicx} 
\usepackage{hyperref}
\usepackage{xcolor}
\usepackage{CJK}
\usepackage{indentfirst}
\usepackage{upgreek}
\usepackage{tabu}
\usepackage{booktabs}
\usepackage{threeparttable}
\usepackage{tabularx}
\usepackage{multirow}
\usepackage{multicol}
\usepackage{arydshln}
\usepackage{makecell}
\usepackage{amsthm} 
\usepackage{caption}

\begin{document}
\title{Interpretable Remote Sensing Image Classification with Limited Labels Based on Active Learning of Deep Belief Rules}
\author{Lianmeng Jiao, \IEEEmembership{Member, IEEE}, Zijing Wang and Jiawei Wu \thanks{This work was funded by the National Natural Science Foundation of China (Grant No. 62171386), the Xianyang Science and Technology Plan Project (Grant No. L2026ZDYFRGZN011), and the National Key Laboratory of Air-based Information Perception and Fusion (Grant No. 202614). (Corresponding author: Lianmeng Jiao.) 

The authors are with the School of Automation, Northwestern Polytechnical University, Xi'an 710072, P. R. China, and are also with the MOE Laboratory of Information Fusion Technology (LIFT), Xi’an 710072, P. R. China (e-mail: jiaolianmeng@nwpu.edu.cn, wangzijing@mail.nwpu.edu.cn, wjwwujiawei@mail.nwpu.edu.cn).}}

\markboth{}
{}

\maketitle

\begin{abstract}
Remote sensing image classification is the core of intelligent interpretation of remote sensing images, and trustworthy decisions are critical to many safe-critical applications. Currently, this field faces two major challenges in trustworthiness guarantee: first, the black-box nature of deep learning models leads to poor interpretability of classification decisions, which impairs the trustworthiness of the results; second, the contradiction between the models' reliance on large-scale labeled samples and the high cost of annotation causes a decline in model reliability when labeled data is scarce, thus triggering doubts about the trustworthiness of classification decisions. To address the above problems, this paper proposes a framework based on Prototype-based Deep Belief Rules (PDBR) and Deep Reinforcement-based Active Learning (DRAL) to construct a more interpretable remote sensing image classification model with limited labels. This method first leverages the prototype-based deep belief rules to construct an interpretable process for remote sensing image classification. Second, it adaptively searches for the optimal sample selection policy based on DRAL by introducing the group relative policy optimization mechanism; meanwhile, it takes PDBR-based interpretable classifier to design smoother and denser reward signals, and relies on group relative rewards to achieve stable policy update and efficient policy search. Finally, it builds a cyclic iterative framework of the sample selector and the interpretable classification model, which ensures the classification performance while reducing the cost and demand for expert annotation. Experimental results show that this method significantly reduces the number of labeled samples while maintaining high classification accuracy and interpretability.
\end{abstract}


\section{Introduction}
\IEEEPARstart{I}{n} recent years, deep learning has been widely adopted in the field of remote sensing image classification because of its powerful representation capability\cite{lei2021capsule, liu2024remote, zhang2025uav}. However, it still faces several challenges in critical applications with stringent requirements for trustworthy decision-making: first, the black-box nature of deep learning models leads to poor interpretability of the classification process, making it difficult to intuitively present the decision-making logic of the models, thereby undermining the trustworthiness of classification results; second, there exists a contradiction between models' strong dependence on large-scale labeled samples and the high cost of remote sensing image annotation, which results in a decline in model reliability in scenarios with scarce labeled data and thus affects the trustworthiness of classification results\cite{pal2024gricnn, guo2025interpretable, Gavade2026FN}.

Aiming at the insufficient interpretability of deep learning-based remote sensing image classification models, researchers have proposed five mainstream frameworks. First, visualization and saliency mapping methods (e.g., Gradient-weighted Class Activation Mapping, Spectral-Grad-CAM) reveal model-focused key regions\cite{Ebrahimi2025}, but they are only post-hoc, without guiding model training and with limited fine-grained interpretation. Second, surrogate model-based local explanation methods (e.g., Local Interpretable Model-agnostic Explanations, Shapley Additive Explanations) characterize complex network decision boundaries\cite{Oveis2023, qin2025underwater}, yet their local results are hard to generalize globally, and these methods have high computational overhead as feature dimensions increase. Third, intrinsically interpretable network architectures (e.g., interpretable CNNs\cite{li2025copula, guo2022network, xiong2024cognet}, neuro-symbolic networks\cite{zhang2018visual}) enhance transparency while maintaining performance, but additional constraints sacrifice inference efficiency and increase design complexity. Fourth, prototype and case-based reasoning methods (e.g., prototype-based metric networks) provide example-driven reasoning\cite{Wang202316}, but are affected by noisy samples and have poor adaptability to spatial variation. Fifth, hybrid methods combining deep learning and traditional machine learning boost interpretability\cite{gu2020semi, meher2021interpretable}, but have flaws in feature fusion, reasoning formalization and prototype processing. In general, the above strategies fail to balance feature preservation, interpretability and scalability, and a unified high-accuracy, high-interpretability decision model is urgently needed.

To address the unreliability of deep learning-based image classification in label-scarce scenarios, scholars have proposed solutions including semi-supervised learning, self-supervised learning, few-shot learning, data augmentation, generative learning, and active learning. Semi-supervised learning exploits latent features from limited labeled and massive unlabeled samples\cite{schmarje2021survey, zhang2024semi, li2023few} but relies heavily on pseudo-label quality and is prone to reinforcing false pseudo-label; self-supervised learning acquires transferable features through pre-training\cite{huang2022survey, wang2022self, Möllenbrok2023active} yet requires extensive supervised fine-tuning and lacks stability in extreme few-shot scenarios; few-shot learning achieves limited-sample adaptation via metric or meta-learning\cite{song2023comprehensive} but depends on massive prior task training and adapts poorly to complex practical scenes; data augmentation expands datasets via sample transformation\cite{zhang2017mixup} but its effectiveness is limited by transformation rationality, with excessive operations causing feature distortion; generative learning synthesizes samples for dataset expansion\cite{liu2024review} yet produces samples with blurred textures and spectral distortion, failing to match real remote sensing data features. Among these, active learning—a highly practical and scalable core technology—differs from passive unlabeled data utilization paradigms\cite{jiang2024less, Wuttke201811, gal2017deep}: it establishes a human-machine collaborative mechanism to select the most informative unlabeled samples for annotation via designed strategies, maximizing model performance gains within limited labeling budgets. Existing active learning branches (uncertainty\cite{gal2017deep}, representativeness\cite{sener2017active}, density or diversity\cite{ash2019deep}, generative or adversarial learning\cite{zhu2017generative, Yang202417}) suffer from redundancy, bias, sampling concentration, unstable training or poor adaptability. Notably, Deep Reinforcement-based Active Learning (DRAL)—the most promising solution for remote sensing label scarcity—adaptively finds optimal sample selection policy for complex data distributions to maximize performance with limited labels by modeling sampling as a Markov Decision Process (MDP) and optimizing policies via reinforcement learning\cite{patel2024active, casanova2020reinforced, wang2020deep}. However, for the considered remote sensing image classification application, the current DRAL framework faces state modeling difficulties, high computational cost, local optimality due to improper reward functions, unstable convergence, and weak generalization from extensive interactions.

Aiming at the above two key issues in trustworthiness construction for remote sensing image classification, this paper explores interpretable remote sensing classification with limited labels to balance performance and interpretability and to achieve performance comparable to that with sufficient labels under limited labeling conditions. The contributions of this paper are as follows.
\begin{enumerate}
    \item DRAL-PDBR Framework: We developed an interpretable remote sensing classification framework with limited labels by integrating DRAL and PDBR. DRAL adaptively optimizes sample selection to achieve equivalent performance with limited labels, while the transparency of PDBR reconciles model performance and interpretability. Through the iterative training of them, the collaborative unification of the framework jointly balances classification performance, interpretability, and annotation cost.
    \item PDBR-based Interpretable Classifier: We proposed a new interpretable classifier with prototype-based deep belief rules to classify remote sensing images. This method first conducts intra-class prototype screening based on confidence peak evidence clustering. The antecedents of the rules are constructed based on the learned prototypes. The consequents of the rules are embedded in the confidence distribution to construct a new type of deep belief rule. Secondly, a new method for updating deep belief rules was proposed. Prototypes were selected from the remaining data and the deep belief rule base was dynamically updated and optimized in a data stream manner. The prototypes will be used to update existing rule prototypes, supplement rule feature antecedents or generate new rules. Finally, a new reasoning method for the deep belief rule base was proposed. This method enables precise classification of remote sensing images while enhancing the reasoning efficiency of the model.
    \item DRAL-based Sample Selector: We proposed a new sample selector with optimized deep reinforcement-based active learning strategy. It introduces Group Relative Policy Optimization(GRPO) to stabilize policy update via group relative rewards. We designed a denser, more stable and more diverse reward-punishment strategy based on PDBR to explore the optimal sample selection policy, and achieved equivalent performance under limited labels.
    \item Superior Experimental Results: We conducted comprehensive experimental verification based on multiple benchmark remote sensing image datasets. The experimental results demonstrate that our proposed framework exhibits superior interpretability compared with other rule-based interpretable image classification models; meanwhile, in label-scarcity experiments, it achieves more robust and efficient performance than other mainstream active learning methods; finally, in runtime analysis experiments, it also shows excellent efficiency.
\end{enumerate}

The rest of this article is arranged as follows. In \autoref{section:methodology}, we introduce the proposed DRAL-PDBR framework and its components. In \autoref{section:experiments}, we present the experimental results and analysis. Finally, we conclude the paper in \autoref{section:conclusion}.

\section{Methodology}\label{section:methodology}
To address the aforementioned issues, we propose an interpretable remote sensing image classification model DRAL-PDBR by integrating active learning with deep belief rules. We will introduce the overall framework of the model in Section \ref{subsection:overall_framework}. In Section \ref{subsection:basic_classifier}, a novel interpretable classifier PDBR is proposed, with a brief illustration of its interpretability mechanism and training process. In Section \ref{subsection:sample_selector}, the design and training process of the DRAL-based sample selector are elaborated in detail.

\subsection{Overall Framework}\label{subsection:overall_framework}

\begin{figure*}[!ht]
    \centering
    \includegraphics[width=1.0\textwidth]{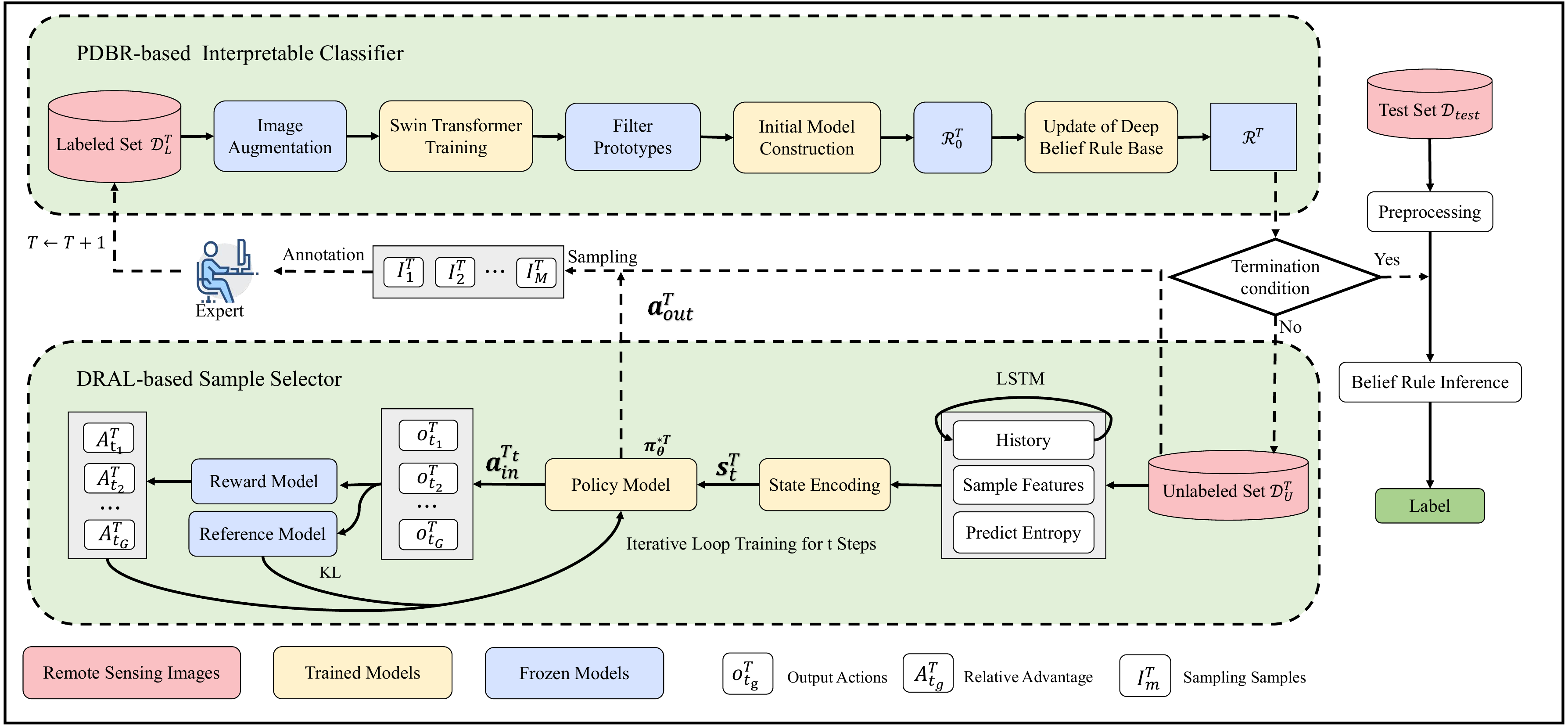}
    \caption{Overall framework of DRAL-PDBR}
    \label{fig:overall_framework}
\end{figure*}

The framework diagram of our proposed DRAL-PDBR is illustrated in \autoref{fig:overall_framework}. The framework mainly consists of two modules: a PDBR-based interpretable classifier and a DRAL-based sample selector. The overall algorithm consists of four main stages: Firstly, the PDBR-based interpretable classifier for remote sensing images is trained using the labeled remote sensing image dataset $\mathcal{D}_L^T$ (where $T$ represents the number of model iterations). Secondly, a sample selector is trained using the GRPO network and the optimal sample selection strategy $\pi^{*T}$ for the current iteration step is obtained. Thirdly, samples are sampled from the unlabeled dataset $\mathcal{D}_U^T$ based on the sample selection policy $\pi^{*T}$ to supplement the labeled set. Finally, belief rule reasoning is performed based on the deep belief rule base.

Specifically, at iteration $T$, the PDBR-based interpretable classifier is trained on augmented labeled dataset $\mathcal{D}_L^T$ via PDBR to obtain deep belief rule base $\mathcal{R}^T$, with convergence judged by preset criteria. If unconverged, a DRAL-based sample selector is constructed on $\mathcal{R}^T$ and unlabeled dataset $\mathcal{D}_U^T$, deriving optimal sample selection policy $\pi^{*T}$ through multi-round strategy optimization. High-value samples are then selected from $\mathcal{D}_U^T$ via optimal policy $\pi^{*T}$ for expert annotation, updating the labeled set to $\mathcal{D}_L^{T+1}$. This process repeats until termination conditions are met; finally, the converged $\mathcal{R}^T$ performs belief rule reasoning on test dataset $\mathcal{D}_{test}$ to output category labels, achieving reliable remote sensing image classification. Notably, PDBR is retrained from scratch on updated $\mathcal{D}_L^T$ in each active learning iteration $T$ instead of incremental training.

To improve the readability and facilitate the understanding of the proposed method, we summarize the main notations used throughout this section in \autoref{tab:notation}. Each notation is defined with its meaning, value range, and the section where it appears.

\begin{table*}[htbp]
\centering
\caption{Summary of key notations}
\label{tab:notation}
\renewcommand{\arraystretch}{1.5}
\begin{tabular}{c c c c}
\hline
Notation & Meaning & Range & Appearance \\
\hline
$T$ & number of active learning iterations & $\mathbb{N}^+$ & Section II-C-1  \\
$t_{max}$ & Maximum number of GRPO training steps per iteration & $\mathbb{N}^+$ & Section II-C-1 \\
$G$ & Number of candidate action groups sampled per policy evaluation step during training & $\mathbb{N}^+ $ & Section II-C-2 \\
$K$ & Number of samples selected per candidate action group during training & $\mathbb{N}^+$ & Section II-C-2 \\
$M$ & Number of samples actually annotated per active learning iteration after obtaining the optimal policy & $\mathbb{N}^+$ & Section II-C-5 \\
$\alpha$ & Weighting coefficient balancing primary and auxiliary actions & $[0, 1]$ & Section II-C-2 \\
$\beta_1, \beta_2, \beta_3$ & Weighting coefficients for the reward function components & $[0, 1]$ & Section II-C-3 \\
$\gamma$ & Weight for the annotation penalty term & $[0, 1]$ & Section II-C-3 \\
$\eta$ & Fusion coefficient balancing intra-diversity and inter-diversity rewards & $[0, 1]$ & Section II-C-3 \\
$r_{t_i}^T$ & Raw reward for the $i$-th action group $o_{t_i}^T$ at GRPO step $t$ in iteration $T$ & $[0, 1]$ & Section II-C-3 \\
$A_{t_i}^T$ & Relative advantage of action $o_{t_i}^T$ (group-normalized reward) & $\mathbb{R}$ & Section II-C-3 \\
$\beta$ & Regularization coefficient for KL divergence & $[0, 1]$ & Section II-C-4 \\
\hline
\end{tabular}
\end{table*}

\subsection{PDBR-based Interpretable Classifier}\label{subsection:basic_classifier}
Prototype-based deep rule classification models offer promising solutions to the poor interpretability of deep learning-based classifiers. While Gu et al.'s prototype-based deep fuzzy rule base balances performance and interpretability\cite{gu2018semi,gu2020self,gu2020semi}, it has limitations: insufficient high-dimensional representational capability due to fuzzy disjunctive rules, and impaired decision interpretability caused by global mean prototype updates that disrupt prototype-image correspondence. To address these, the PDBR method integrates deep learning feature extraction with belief rule reasoning transparency, constructing an initial model via intra-class prototype selection, reconstructing rules into conjunctive forms with embedded belief distributions, and proposing a rule base dynamic update strategy to achieve accurate, interpretable classification.

The PDBR consists of two stages: initial deep belief rule base construction and rule base update. The training set is split into two subsets for initial model building and iterative updating. The initial model anchors category boundaries in the feature space to avoid noise and data distribution interference in rule construction, while the update stage completes the rule base to enhance feature space characterization and model generalization. The rule antecedents are reconstructed from disjunctive to conjunctive forms and adopt a novel prototype update strategy to boost representational capability and interpretability; consequents embed belief distributions to accurately characterize category boundaries. The conjunctive rule structure is shown in Eq. (\ref{eq:deep_belief_rule}).

\begin{equation}\label{eq:deep_belief_rule}
    \begin{aligned}
        R^0_c:\;\;&\text{IF}\;(I\sim P^0_{c,1})\;\text{and}\;\cdots\;\text{and}\;(I\sim P^0_{c,N_c}),\\
        &\text{THEN}\;\{(D_1,\beta_1),\cdots,(D_C,\beta_C)\},
    \end{aligned}
\end{equation}
where $R^0_c$ denotes the $c$-th rule in the initial rule base, $P^0_{c,i}$ represents the $i$-th prototype in the $c$-th rule, $I$ denotes the input image, and $(D_c,\beta_c)$ denotes the $c$-th category label and its belief value, respectively.

\subsubsection{Initial Model Construction}
Let the remote sensing image training dataset be denoted as $\mathcal{D}^T_L=\{x_1, x_2, \cdots, x_i, \cdots, x_n\}$ with the corresponding ground-truth label set $Y=\{y_1,y_2,\cdots,y_i,\cdots,y_n\}$. The dataset is partitioned into two subsets by the hyperparameter split ratio for the initial construction and subsequent update of the deep belief rule base, respectively. Among them, the construction of the initial model of the deep belief rule base mainly consists of the following three key components:

First, the pre-trained Swin Transformer is utilized to extract features from remote sensing images and perform normalization, generating the feature set $\mathcal{F}=\{f_1,f_2,\cdots,f_i,\cdots,f_n\}$. Second, intra-class representative prototypes are selected based on the confidence peak evidential clustering algorithm proposed by Su et al. to construct the initial deep belief rule base $\mathcal{R}^0$. Specifically, the belief values $Bel$ and distances $\delta$ between samples are calculated separately to construct the $Bel$-$\delta$ decision graph proposed by Su et al.\cite{su2018bpec}. Samples satisfying the condition in Eq. (\ref{eq:decision_condition}) are selected as prototypes, and the initialization of rule antecedents (including prototype sets, feature sets, support degrees, and radii) is completed in accordance with Eq. (\ref{eq:init_dbr}).

\begin{equation}\label{eq:decision_condition}
    \begin{aligned}
    &\text{IF } Bel_i \geq Bel_{\text{min}} \text{ and } \delta_i \geq \delta_{\text{min}}, \\  
    &\text{THEN } x_i \text{ be selected as } P_{\text{new}}.
    \end{aligned}
\end{equation}
where $Bel_i$ and $\delta_i$ denote the belief value and distance of the $i$-th sample, respectively, $Bel_{\text{min}}$ and $\delta_{\text{min}}$ are the minimum belief value and distance thresholds, which are both given by user, and $P_{\text{new}}$ denotes the newly selected prototype.

\begin{equation}\label{eq:init_dbr}
    \begin{aligned}
    &P^c = \{\mathcal{P}^0_{c,1}, \cdots, \mathcal{P}^0_{c,N_c}\}, \\
    &F_c = \{f_1, \cdots, f_{N_c}\}, \\
    &s^c_i = 1, \quad r^c_i = \delta_i.
    \end{aligned}
\end{equation}
where $P^c$ denotes the prototype set of the $c$-th rule, $N_c$ denotes the number of prototypes in the $c$-th rule, $F_c$ denotes the feature set of the $c$-th rule, $s^c_i$ denotes the support degree of the $i$-th prototype in the $c$-th rule, and $r^c_i$ denotes the radius of the $i$-th prototype in the $c$-th rule.

Finally, based on the prototype set $\mathcal{P}^0$ selected via the $Bel$-$\delta$ decision graph, the initial deep belief rule base $\mathcal{R}^0$ is obtained.

\subsubsection{Update of Deep Belief Rule Base}
After obtaining the initial deep belief rule base, the remaining remote sensing images are used to update the rule base for more explicit characterization of the category feature space and improved model generalization. Without distinguishing sample category labels, a $Bel$-$\delta$ decision graph is constructed for the remaining data to select representative samples for rule base updating. The prototype set $\mathcal{P}^1$ is derived from the remaining data. For each prototype $P^1_i\;(i=1,\cdots,L)$, the initial rule base $\mathcal{R}^0$ is iteratively updated via the proposed algorithm, with the assignment of $P^1_i$ determined by three strategies: updating an existing rule's antecedent, serving as a new antecedent for an existing rule, or acting as the first antecedent of a new rule. Detailed steps are as follows:

Calculate the $L_2$ norm between $P^1$ and all antecedents in $\mathcal{R}^0$ to get distance vector $\bf{d}$. If Condition 1 ($d_i \leq \rho_1 \times r^c_q$, $\rho_1 \in (0,1]$, $r^c_q$ is antecedent radius) is satisfied, select the smallest $q,c$ to update the $q$-th antecedent of the $c$-th rule. A prototype list is maintained for each antecedent, selecting the highest-belief prototype; increment $s^c_q$ by 1 and update radius to $r^c_q=r^c_q\times \alpha$ ($\alpha \in (1,\infty)$).

If Condition 1 fails, calculate global average distance $\bar{d}$ and each rule's antecedent average distance $\bar{d_1},\cdots,\bar{d_N}$. If Condition 2 ($\bar{d}\leq \rho_2 \times \bar{d_l}$, $\rho_2 \in [1,\infty)$) is satisfied, select the rule with the shortest $\bar{d_l}$ to initialize $P^1_i$ as its new antecedent. Satisfying either condition updates the rule consequent's belief distribution $\boldsymbol\beta^k_{C\times 1}$.

If neither condition holds, take $P^1_i$ as the first antecedent of new rule $R_{new}$, construct it per the initial model and add to $\mathcal{R}^0$. Iterate all prototypes in $\mathcal{P}^1$ to obtain the fully updated rule base $\mathcal{R}^T$.

\subsubsection{Deep Belief Rule Inference}
For an instance to be tested, it is first necessary to conduct image preprocessing, extract feature vectors with Swin Transformer, further activate several rules in the deep belief rule base, and further obtain the predicted class label of the instance to be tested based on the inference algorithm of deep belief rule.

Gu et al.'s method directly selects the rule with the maximum activation degree as the final activated rule after obtaining the activation degrees of each rule. However, in complex remote sensing image classification tasks, test samples in class-overlapping regions may produce similar activation degrees for multiple rules, and selecting only the rule with the maximum activation degree at this point is prone to bias. To address this, we introduce the hyperparameter activation threshold $\epsilon $. If the maximum activation degree of the rule is greater than the difference in activation degrees with all other rules by more than $\epsilon $, then select this maximum activation degree rule as the final activated rule; otherwise, select the maximum activation degree rule and all rules whose activation degree difference is within the range of $\epsilon $. This method not only alleviates the classification failure problem of test samples in overlapping class regions, but also reduces the computational complexity when the activation degree difference is significant, ensuring the efficiency of model inference.

\subsection{DRAL-based Sample Selector}\label{subsection:sample_selector}
Active learning deviates from strict MDP assumptions, yet can be approximately modeled as a solvable decision-making process via rational state representation and historical encoding under the deep reinforcement learning framework, laying a theoretical foundation for using reinforcement learning to find the optimal sample selection policy. On this basis, the active learning process is approximated as a reinforcement learning-solvable decision process, and a DRAL-based sample selector is proposed to adaptively search for the optimal sample selection policy at the current iteration via policy optimization.

\subsubsection{State Evaluation}
As shown in \autoref{fig:overall_framework}, the initial deep belief rule base $\mathcal{R}^0$ is obtained by training the initial labeled dataset $\mathcal{D}_L^0$ with PDBR. At iteration $T$, a GRPO state evaluation module is constructed based on the current $\mathcal{R}^T$ and unlabeled dataset $\mathcal{D}^T_U$, which performs global state encoding on the unlabeled sample pool to generate the joint state $s^T_t$ ($t=0,\cdots,t_{max}$) for iteration $T$. The evaluation process includes three core components:

\begin{itemize}
    \item Sample features: The feature set $\mathcal{F}^T_U$ of $\mathcal{D}^T_U$ is extracted by $\mathcal{R}^T$, then compressed into low-dimensional features via linear transformation and normalization for subsequent state encoding and policy network input.

    \item Sample prediction entropy: $\mathcal{R}^T$ infers on $\mathcal{D}^T_U$ to obtain predicted probability distributions and the corresponding prediction entropy set $\bf{e}^T_U$. The prediction entropy of sample $x_i$ is calculated by 
    \begin{equation}\label{eq:predict_entropy}
        e_i = -\sum_{c=1}^{C}p(c|x_i)\log p(c|x_i),
    \end{equation}
    where $p(c|x_i)$ is the probability of $x_i$ belonging to category $c$ and $C$ is the category number. Prediction entropy reflects the model's prediction uncertainty for samples, with higher values indicating greater sample annotation value.

    \item Historical traces: LSTM network maintains the historical traces of the last $L_{history}$ sample selections to characterize the historical dependence of sample selection; the sequence is dynamically updated after each selection and incorporated into subsequent state decision-making.

\end{itemize}

A state fusion encoding layer fuses $\mathcal{F}^T_U$, $\bf{e}^T_U$ and historical traces to generate the joint state $s^T_t$, providing a unified state representation for subsequent action selection.

\subsubsection{Action Selection}\label{subsubsection:Action Selection}
At iteration $T$, after completing state evaluation on $\mathcal{D}^T_U$ to obtain joint state $s^T_t$, action sampling is performed based on the current policy $\pi(s^T_t)$. At each time step $t$, the policy network generates $G$ sets of candidate actions $\mathbf{a}_{in}^{T_t}=\{o_{t_1}^T,\cdots,o_{t_G}^T\}\in \mathbb{R}^{G\times K}$ (where $K$ is the number of samples selected per set), with each action set decomposed into primary and secondary actions as follows:
\begin{itemize}
\item Primary action: The sample value evaluation head maps the joint encoded state via a fully connected layer to output an information density score $u_i$ for each sample $x_i$ in $\mathcal{D}^T_U$, serving as the core decision-making basis.
\item Secondary action: An auxiliary sample diversity evaluation head outputs a diversity score $v_i$ for each $x_i$, imposing structural diversity constraints to balance GRPO network exploration and exploitation and avoid local optima.
\end{itemize}

The scores $u_i$ and $v_i$ are weighted and fused to obtain the comprehensive sample score $\mu_i$ for policy selection, as shown in 
\begin{equation}\label{eq:action selection}
    \mu_i = \alpha u_i + (1-\alpha)v_i,
\end{equation}
where $\alpha\in[0,1]$ is the weight coefficient adjusting the relative importance of value-driven and diversity-driven selection. Sample scores $\mu_i$ are sorted, with the top $K$ samples selected to form action $o_{t_i}^T$. Repeating this process yields $G$ sets of candidate actions $\mathbf{a}_{in}^{T_t}$ at time step $t$, laying the foundation for subsequent reward evaluation and policy update.

\subsubsection{Reward Strategy}\label{3}
To solve the sparse and unstable reward signal problem in deep reinforcement-based active learning, a reward and punishment strategy is designed by combining PDBR structural characteristics, which stably feeds back PDBR's state and performance changes into dense, reliable rewards for GRPO. As the reward function directly participates in GRPO's policy gradient update, it requires a clear physical interpretation, consistent dimensions and numerical stability to avoid gradient oscillation.

At time step $t$ of iteration $T$, a normalized reward $r^T_{t_i}$ is assigned to each action set $o^T_{t_i}$ in the $G$ candidate action sets generated by the policy network, guiding the policy to optimize for high information value, strong diversity and low annotation cost. A weighted global reward function is designed as 
\begin{equation}\label{eq:reward function}
    r^T_{t_i} = \beta_1 \cdot \hat{r}_{val} + \beta_2 \cdot \hat{r}_{div} + \beta_3 \cdot \hat{r}_{margin} - \gamma \cdot \hat{r}_{annotation},
\end{equation}
where $\hat{r}_{(\cdot)}$ is the normalized result of each component, and $\beta_1, \beta_2, \beta_3, \gamma$ are custom weight coefficients. The core definitions and physical implications of each component are as follows:

\begin{itemize}
\item Value reward $r_{\text{val}}$: Measures the contribution of selected samples to PDBR parameter update, characterizing prediction uncertainty via cross-entropy between the predicted one-hot and probability distributions of the $K$ samples (Eq. (\ref{eq:reward val simplify})). A larger cross-entropy indicates higher sample uncertainty and update value, forming a model update-policy adjustment closed loop to accelerate convergence.
\begin{equation}\label{eq:reward val simplify}
r_{\text{val}} = -\frac{1}{K}\sum_{k=1}^{K}\log p(\hat{y}_k|x_k),
\end{equation}
where $p(\hat{y}_k|x_k)$ is the predicted probability of sample $x_k$ belonging to class $\hat{y}_k$, $\hat{y}_k$ is the predicted class label.

\item Diversity reward $r_{div}$: Describes the distribution difference of selected samples in the feature space to balance policy exploration and exploitation, consisting of intra-action diversity reward $r_{div}^{in}$ and rule antecedent-driven inter-diversity reward $r_{div}^{out}$ with weighted fusion (Eq. (\ref{eq:reward diversity}), $\eta\in[0,1]$ is the weight). Jensen-Shannon (JS) divergence (Eq. (\ref{eq:JS})) is used to measure distribution differences, with feature vectors mapped to pseudo-probability distributions via Softmax for calculation requirements; the two sub-rewards are calculated as 
\begin{equation}\label{eq:reward diversity}
r_{div} = \eta \cdot r_{div}^{in} + (1 - \eta) \cdot r_{div}^{out},
\end{equation}
where $\eta$ is the weight coefficient of the two sub-rewards.

\begin{equation}\label{eq:JS}
    \begin{aligned}
        &\mathrm{JS}(P \Vert Q)=\frac{1}{2}\mathrm{KL}(P \Vert M)+\frac{1}{2}\mathrm{KL}(Q \Vert M),\\
        &M = \frac{1}{2}(P+Q),
    \end{aligned}
\end{equation}
where $\mathrm{KL}(P \Vert Q)$ is the Kullback-Leibler divergence between distributions $P$ and $Q$, and $M$ is the average distribution of $P$ and $Q$.

\begin{equation}\label{eq:reward diversity in}
    \begin{aligned}
    r_{div}^{in} &= \frac{2}{K(K-1)}\sum_{1 \leq p < q \leq K}\\ &\mathrm{JS}\!\left(Softmax(f_p) \,\Vert\, Softmax(f_q)\right), \\
    \end{aligned}
\end{equation}
\begin{equation}\label{eq:reward diversity out}
    \begin{aligned}
    r_{div}^{out} &=\frac{1}{K}\sum_{p=1}^{K}\frac{1}{|\mathcal{F}^T_R|}\\ &\sum_{j=1}^{|\mathcal{F}^T_R|}\mathrm{JS}\!\left(Softmax(f_p) \,\Vert\, Softmax(f^R_j)\right).
    \end{aligned}
\end{equation}
where $f_p$ is the $p$-th sample feature vector, $Softmax(f_p)$ is the Softmax function of feature vector $f_p$, $f^R_j$ is the $j$-th rule antecedent feature vector, and $\mathcal{F}^T_R$ is the set of rule antecedent feature vectors at time step $t$.

\item Classification margin reward $r_{margin}$: Characterizes sample information value from the decision boundary to supplement $r_{\text{val}}$. The sample classification margin is the difference between the maximum and second maximum predicted probabilities (Eq. (\ref{eq:margin definition})), and the reward is the negative mean of the margins of selected samples (Eq. (\ref{eq:reward margin})), guiding the policy to focus on high-value samples at the decision boundary.
\begin{equation}\label{eq:margin definition}
m(x_k)=p_{(1)}(x_k)-p_{(2)}(x_k),
\end{equation}
where $p_{(1)}(x_k)$ and $p_{(2)}(x_k)$ are the maximum and second maximum predicted probabilities of sample $x_k$, respectively.
\begin{equation}\label{eq:reward margin}
r_{margin}=-\frac{1}{K}\sum_{k=1}^{K}m(x_k).
\end{equation}

\item Annotation punishment $r_{annotation}$: Depicts the actual sample annotation cost (Eq. (\ref{eq:reward annotation})), restricting excessive policy annotation to balance exploration efficiency and cost control, where $|X^T_{t_i}|=K$ is the number of selected samples and $|\mathcal{U}^T|$ is the scale of the current unlabeled sample pool.
\begin{equation}\label{eq:reward annotation}
r_{annotation}=\frac{|X^T_{t_i}|}{|\mathcal{U}^T|},
\end{equation}
where $X^T_{t_i}$ is the set of selected samples at time step $t_i$.

\end{itemize}

The normalized rewards of the $G$ action sets are used to calculate the relative reward $A^T_{t_i}$ (Eq. (\ref{eq:relative reward})), which serves as the final reward signal for GRPO gradient update. Constructed based on the relative superiority of actions in the same batch, it introduces an adaptive baseline and standardizes the reward scale, reducing the variance of gradient estimation and improving numerical stability; additionally, it eliminates the need for an extra value network, thus cutting computational overhead.
\begin{equation}\label{eq:relative reward}
    A^T_{t_i} = \frac{r^T_{t_i} - \bar{r}^T_t}{\sigma^{T_t}_r + \epsilon},
\end{equation}
where $\bar{r}^T_t$ is the batch mean reward, $\sigma^{T_t}_r$ is the standard deviation, and $\epsilon$ is a small positive number to prevent division by zero.

\subsubsection{Objective Function}\label{4}
For the value-network-free DRAL-based sample selector, its objective function is tailored to sample selection needs: inheriting PPO's importance sampling and clipped updates for training stability, constructing advantage signals via intra-group relative rewards for critic-network-free controllable policy updates, and introducing a reference policy constraint to guide early local search and boost policy performance and stability within limited epochs. Core-Set\cite{sener2017active} serves as the reference policy, transforming active learning into a minimum coverage radius problem to select representative samples maximizing unlabeled distribution coverage; it is well-compatible with PDBR, balancing sample diversity and representativeness to provide a stable prior reference for GRPO policy optimization.

First, the policy update probability ratio is defined as Eq. (\ref{eq:grpo probability ratio}), which measures the policy's probability change for the same action in the same state to control the update step size:
\begin{equation}\label{eq:grpo probability ratio}
    \rho^{T_t}_i=\frac{\pi_{\theta}(o^{T_t}_i \mid s^T_t)}{\pi_{\theta_{old}}(o^{T_t}_i \mid s^T_t)},
\end{equation}
where $\pi_{\theta}$ is the current policy, $\pi_{\theta_{old}}$ is the previous round's policy distribution, and $s^T_t$ is the current state representation.

On this basis, the sample selection policy's objective function is defined as 
\begin{equation}\label{eq:objective}
\begin{aligned}
\mathcal{J}_{DRAL}(\theta)=&\mathbb{E}_{t,i}\Big[\min\!\big(\rho^{T_t}_i A^{T_t}_i,\;\mathrm{clip}(\rho^{T_t}_i, 1-\epsilon, 1+\epsilon) A^{T_t}_i\big)\\&-\beta D_{KL}(\pi_{\theta}\Vert\pi_{\theta_{ref}})\Big],
\end{aligned}
\end{equation}
where $A^{T_t}_i$ is the advantage signal from intra-group relative rewards, $\epsilon$ is the clipping hyperparameter, $\beta$ is the KL divergence regularization weight, and $\pi_{\theta_{ref}}$ is the reference policy distribution. This function adjusts action selection probability based on the advantage signal's sign; clipping limits probability ratio variation to avoid training instability, and the KL divergence term suppresses policy divergence and guides local search.

\subsubsection{Training Process}\label{5}
After the state evaluation, action selection, reward-penalty strategy, and objective function are designed, the DRAL-based sample selector learns the optimal sample selection policy $\pi^{*T}_{\theta}$ at iteration step $T$ through multi-round policy optimization. It takes the environmental state determined by $\mathcal{R}^T$ and $\mathcal{D}^T_U$ as input. The core process is as follows:

\begin{itemize}
\item Initialization: At iteration step $T$, based on $\mathcal{R}^T$ and $\mathcal{D}^T_U$, the GRPO policy network parameters $\theta$ are initialized via the Xavier initialization method, with $\theta_{old}=\theta$. Meanwhile, a historical trace buffer is initialized for subsequent state construction.

\item State construction: At time step $t$, the joint state $s^T_t$ is constructed according to the state evaluation method, combining the features and prediction entropy of $\mathcal{R}^T$ and $\mathcal{D}^T_U$ with historical selection traces.

\item Action sampling: Under state $s^T_t$, $G$ sets of candidate actions $\{o^T_{t_1},\dots,o^T_{t_G}\}$ are sampled according to the current policy $\pi_\theta(\cdot\mid s^T_t)$, where each set contains $K$ samples selected from $\mathcal{D}^T_U$.

\item Reward evaluation: For each action set $o^T_{t_i}$, all reward components are calculated in accordance with the reward and punishment strategy, and the total reward $r^T_{t_i}$ is obtained after normalization of these components.

\item Relative reward calculation: Treating the rewards of the $G$ action sets as a local sample set, intra-group standardization is performed according to Eq. (\ref{eq:relative reward}) to calculate the relative reward $A^T_{t_i}$, which characterizes the relative performance of each action within the set.

\item Loss calculation and parameter update: Based on $A^T_{t_i}$ and the probability ratio $\rho^{T_t}_i$, the loss of the policy network is calculated. The parameters $\theta$ are updated using SGD or an adaptive optimizer (e.g., Adam), and $\theta_{old}$ is synchronized for subsequent importance sampling.

\item Historical trace update: The current sample selection results are written into the historical buffer and the state is uodated to $s^T_{t+1}$, which provides a basis for subsequent state evaluation and maintains the policy's perception of historical decisions.

\item Termination criterion: Training converges and terminates if either of the following conditions is met: the preset maximum training steps $t_{max}$ is reached; the improvement of the objective function or average relative reward is below the given threshold for consecutive rounds. Otherwise, return to the state construction step for further training.
\end{itemize}

Upon the completion of training, the obtained optimal policy $\pi^{*T}_{\theta}$ can be directly applied to the actual sample sampling at iteration step $T$.

At iteration step $T$, the optimal sample selection policy $\pi^{*T}_{\theta}$ is obtained via the GRPO policy optimization process. Based on this strategy, practical sampling is conducted on the unlabeled dataset $\mathcal{D}^T_U$ to select $M$ to-be-labeled samples $\mathcal{I} = \{I^T_1, \dots, I^T_M\}$ as the optimal sampling action $\mathbf{a}^T_{out}$. For the convenience of experimental verification, the ground-truth labels of the dataset are directly used to replace the actual expert annotation process. After annotation, the iteration step is updated as $T \leftarrow T+1$, and the sample pools are synchronously updated: $\mathcal{D}^{T+1}_L  \leftarrow \mathcal{D}^T_L \cup \mathcal{I}$ and $ \mathcal{D}^{T+1}_U \leftarrow \mathcal{D}^T_U \setminus \mathcal{I}$.

Through the above steps, the active learning framework completes a closed loop of policy optimization-sample selection-annotation update in each iteration step, thus gradually improving the overall model performance under the condition of low annotation cost. Algorithm \ref{alg:grpo_selector} presents the training algorithm of the sample selector based on GRPO at the iteration step $T$.

\begin{algorithm}
\caption{GRPO-based Sample Selector Training}
\label{alg:grpo_selector}

\begin{algorithmic}[1]
\REQUIRE
    Rule base $\mathcal{R}^T$, unlabeled pool $\mathcal{D}_U^T$, reference policy $\pi_{\theta_{ref}}$, number of action groups $G$, number of samples per action $K$, maximum training steps $t_{max}$

\ENSURE
    Optimal policy $\pi^{*T}_{\theta}$

\STATE Fix environment $(\mathcal{R}^T, \mathcal{D}_U^T)$
\STATE Initialize $\theta_{old} \gets \theta$, history buffer $\mathcal{H}$

\FOR{$t = 1$ \textbf{to} $t_{max}$}
    \STATE Construct state $s_t^T \gets \Psi(\mathcal{R}^T, \mathcal{D}_U^T, \mathcal{H})$

    \FOR{$i = 1$ \textbf{to} $G$}
        \STATE Sample action $o_{t_i}^T \sim \pi_{\theta}(\cdot \mid s_t^T)$
        \STATE Compute reward $r_{t_i}^T \gets \mathcal{R}(o_{t_i}^T)$
    \ENDFOR

    \STATE 
    $\bar{r}_t^T \gets \frac{1}{G} \sum_{i=1}^{G} r_{t_i}^T$, $\sigma_t^T \gets \sqrt{\frac{1}{G} \sum_{i=1}^{G} (r_{t_i}^T - \bar{r}_t^T)^2}$

    \FOR{$i = 1$ \textbf{to} $G$}
        \STATE Compute relative advantage:
        $\displaystyle A_{t_i}^T \leftarrow \frac{r_{t_i}^T - \bar{r}_t^T}{\sigma_t^T + \epsilon}$
        \STATE Compute probability ratio:
        $\displaystyle \rho_{i}^T \leftarrow \frac{\pi_{\theta}(o_{t_i}^T \mid s_t^T)}
               {\pi_{\theta_{old}}(o_{t_i}^T \mid s_t^T)}$
    \ENDFOR

    \STATE 
    $\theta \gets \theta - \eta \nabla_{\theta} \mathcal{L}_{DRAL}
          (\theta; \{ \rho_i^T, A_{t_i}^T \}_{i=1}^{G})$

    \STATE 
    $\theta_{old} \gets \theta$,
    $\mathcal{H} \gets \mathcal{H} \cup \{ o_{t_i}^T \}$

    \IF{convergence criterion is met}
        \STATE \textbf{break}
    \ENDIF
\ENDFOR

\STATE \textbf{return} $\pi^{*T}_{\theta} \gets \pi_{\theta}$

\end{algorithmic}
\end{algorithm}

\section{Experiment and Analysis}\label{section:experiments}
To comprehensively verify the effectiveness of the proposed DRAL-PDBR framework in addressing the dilemmas of existing deep learning-based remote sensing image classification, this section conducts multi-dimensional experiments to systematically validate the algorithm's effectiveness, superiority, and practicality. The specific arrangements are as follows: Section \ref{subsection:experiment_settings} introduces the basic experimental settings, including the remote sensing image datasets used, comparative algorithms, various evaluation metrics and policy network structure; Section \ref{subsection:case_study} conducts a case study to intuitively present the complete training and validation process of DRAL-PDBR; Section \ref{subsection:interpretability_PDBR} performs interpretability experimental verification of PDBR, comprehensively comparing and demonstrating the model's advantages in interpretability through examples to intuitively show the interpretable classification process; Section \ref{subsection:Comparative Experiment of Model Classification Performance} conducts a comparative experiment on model classification performance; Section \ref{subsection:comparison} conducts multi-dimensional comparative experimental analysis between DRAL-PDBR and various mainstream active learning algorithms; Section \ref{subsection:Ablation Experiment} conducts ablation experiment to assess the impact of each key module on the overall performance of the model; Section \ref{subsection:parameter_analysis} carries out algorithm parameter sensitivity analysis; Section \ref{subsection:runtime_analysis} performs algorithm running time analysis to verify the model's engineering practicality.

\subsection{Experiment Settings}\label{subsection:experiment_settings}
This section provides a detailed description of the basic settings of the experiments, including the basic situation of the remote sensing image dataset used in the experiments, the comparison algorithms used in the comparison experiments, the evaluation indicators used in the comparison experiments, the policy network structure.

\subsubsection{Remote Sensing Image Datasets} 
The experiments in this section will be conducted on seven public benchmark remote sensing image datasets, including AID\cite{xia2017aid}, UCM\cite{yang2010bag}, RSSCN7\cite{lu2017remote}, MTARSI\cite{wu2020benchmark}, FGSC-23\cite{zhang2020new}, FGSCR-42\cite{di2021public}, FGSRSIS-23\cite{xiong2024cognet} as well as a self-constructed remote sensing aircraft dataset SIM-aircraft for comprehensive verification experiments.

\subsubsection{Comparison Algorithm} 
To verify the effectiveness of the DRAL-PDBR framework proposed in this section, several classic active learning algorithms and deep reinforcement-based active learning algorithms are selected for comparative experiments. The comparative algorithms adopted include Random Sampling\cite{settles2009active}, the Bayesian model-based DBAL\cite{gal2017deep}, Core-Set\cite{sener2017active}, the DQN-based Deep-QAL for deep reinforcement-based active learning\cite{fang2017learning}, and AL-BHIC\cite{patel2024active}. To verify the superiority of the model's classification performance, the comparison algorithms employed include the classic convolutional neural networks VGG\cite{DBLP6D88B9E289B257B44613EA4BE1000161}, ResNet\cite{DBLPC75AD5CBA41CAA9F7B91941B2B04ED09}, DenseNet\cite{DBLPF61FEBA8C8192B3C55CA33FF8FD73D91}, MobileNet\cite{20200288872 }, EfficientNet\cite{SJLP7AEEC1CF7D87180F02029414717C4E45}, as well as the more recent transformer-based networks such as Swin Transformer\cite{20210086885 }, ViT\cite{20231213754548 }, and the prototype-based Deep Fuzzy Rule (DFR)\cite{gu2020self}. Meanwhile, to verify the interpretability advantage of PDBR, the prototype-based Deep Fuzzy Rule (DFR) reasoning algorithm\cite{gu2020self} and its variant Hierarchical Deep Fuzzy Rule (HDFR) based on hierarchical fuzzy rule generation\cite{gu2020semi} are also introduced for additional comparative experiments, so as to validate the interpretability of the algorithm proposed in this section.

\subsubsection{Evaluation Indicators} 
To comprehensively evaluate the effectiveness of the DRAL-PDBR framework proposed in this paper for active learning tasks, in addition to adopting conventional classification performance metrics (e.g., Accuracy, Precision, Recall and F1-score), we further introduce the performance-annotation cost curve that measures the performance of active learning sampling strategies as the core evaluation criterion. This metric system comprehensively reflects the variation trend of the model's classification performance at different annotation ratios, thus incorporating two key perspectives simultaneously: first, the performance achievable by the model with limited annotation resources (e.g., 10\%, 30\%, 50\%); second, the minimum annotation ratio required for the model to reach the performance of fully supervised learning. In essence, both reflect the performance of the same performance-cost function at different value points, and are uniformly used to quantify the model's sample utilization efficiency and convergence ability.

\subsubsection{Policy Network Structure}
The policy network takes as input the current state vector and the Swin-Transformer features of unlabeled samples, and outputs an optimal set of samples to be annotated. Specifically, it first compresses the 768-dimensional sample features into a 128-dimensional vector via a two-layer fully connected network. This vector is then concatenated with the 512-dimensional state vector produced by the state encoder, and fed into a joint encoder (consisting of two hidden layers with 256 dimensions and Dropout) to generate a joint encoding representation for each sample. Subsequently, the network produces two branches: an uncertainty scoring head and a diversity scoring head. The uncertainty branch applies a single linear mapping followed by a Sigmoid activation to output an uncertainty score for each sample. The diversity branch uses a two-layer fully connected network with a 64-dimensional intermediate layer and an output layer to produce a diversity score. These two scores are fused via a weighted combination to obtain a comprehensive score for each sample. During training, the network is optimized using AdamW with a learning rate of $1 \times 10^{-4}$, and Gaussian noise with a standard deviation of 0.01 is added to the sampling process to encourage exploration.

\subsection{Case Study}\label{subsection:case_study}
The SIM-aircraft self-constructed remote sensing aircraft dataset is used to verify the effectiveness of DRAL-PDBR for high-precision classification with low annotation cost. SIM-aircraft is a self-constructed remote sensing aircraft dataset, which contains a total of 1940 remote sensing images of five types of aircraft, namely B-52, C-5, E-3, F-16 and KC-10, and is used to verify the performance of the algorithm on the fine-grained aircraft classification task. Experimental hyperparameters are set as follows: $T_{\max}=15$, $t_{\max}=50$, $K=16$, $M=80$, $G=10$, $Bel_{\text{min}}=0.6$, $\delta_{\text{min}}=0.6$, $\alpha=0.7$, $\epsilon=0.01$, $\beta_{1,2,3}=2.0,1.0,1.0$, $\gamma=1.8$, $\eta=0.5$, $\lambda=0.01$, $\beta=0.2$, $\lambda_{\max}=0.9$. The initial annotation ratio is set to 0.01, and 16 images are used to construct the initial labeled dataset $\mathcal{D}^0_L$ to analyze the performance evolution under extremely low annotation and present the performance-annotation cost curve.

\subsubsection{Performance Evolution Analysis}

\begin{table*}[!htbp]
\centering
\caption{Performance and annotation cost results of the DRAL-PDBR on the SIM-aircraft dataset}
\label{table:dral_case}
\renewcommand{\arraystretch}{1.2}
\setlength{\tabcolsep}{21pt}
\begin{tabular}{cccccccccc} 
\toprule
\multirow{2}{*}{Iteration $T$} & \multirow{2}{*}{Annotated ratio} & \multicolumn{4}{c}{DRAL-PDBR classification performance} \\
        \cmidrule(lr){3-6}
        & & Accuracy & Precision & Recall & F1-score \\
        \midrule
        0 & 0.0096 & 0.7088 & 0.7345 & 0.7423 & 0.7384 \\
        1 & 0.0609 & 0.9588 & 0.9568 & 0.9585 & 0.9576 \\
        2 & 0.1122 & 0.9794 & 0.9780 & 0.9807 & 0.9791 \\
        3 & 0.1635 & 0.9716 & 0.9715 & 0.9752 & 0.9725 \\
        4 & 0.2147 & 0.9871 & 0.9860 & 0.9891 & 0.9873 \\
        5 & 0.2600 & 0.9974 & 0.9969 & 0.9980 & 0.9974 \\
        \midrule
        FA-PDBR & 1 & 0.9974 & 0.9971 & 0.9968 & 0.9969 \\ 
\bottomrule
\end{tabular}
\end{table*}

\autoref{table:dral_case} presents the classification performance and annotation ratio of DRAL-PDBR at different iteration steps. With only 1\% annotated samples at $T=0$, the accuracy is 0.7088; the accuracy surges to 0.9588 at $T=1$, an increase of about 35\%, indicating that the DRAL-PDBR framework can significantly enhance the model's discriminative ability in the early stage. When iterating to $T=4$, the accuracy reaches 0.9871, close to that of the Full Annotation (FA-PDBR) (0.9974); at $T=5$, the annotation ratio is only 0.2600 while the accuracy hits 0.9974, which is consistent with the FA-PDBR. Moreover, the recall and F1-score are slightly higher than those of the FA-PDBR, improving the recognition ability of minority classes and classification integrity. DRAL-PDBR achieves equivalent or even better performance than the FA-PDBR with only about a quarter of annotated samples, verifying its outstanding ability in efficient sample utilization and performance approximation.

\subsubsection{Runtime Efficiency Analysis}
\autoref{table:dral_case_runtime} shows the training and sampling time of the sample selector at each iteration step. The DRAL-based sample selector has an average training time of about 30.32 s and an average sampling time of only 32.05 ms, which is much lower than the training time of the classifier and has little impact on the overall training process. This indicates that the module does not bring obvious computational burden while achieving efficient sample selection.

\begin{table*}[!htbp]
\centering
\caption{Runtime results of the DRAL-PDBR on the SIM-aircraft dataset}
\label{table:dral_case_runtime}
\renewcommand{\arraystretch}{1.2}
\begin{tabular}{cccc} 
\toprule
Iteration $T$ & Annotated ratio & Sample selector training time/s & Sample selector sampling time/ms \\ 
\midrule
1    & 0.0609              & 12.8664 & 28.3546  \\
2    & 0.1122              & 19.8297 & 19.5284  \\
3    & 0.1635              & 29.8230 & 36.3103  \\
4    & 0.2147              & 39.9399 & 37.6256  \\
5    & 0.2600              & 49.1522 & 38.4264  \\ 
\midrule
\multicolumn{2}{c}{Average time}   & 30.3222   & 32.0491     \\
\toprule
\end{tabular}
\end{table*}

\subsection{Interpretability Classification Verification of PDBR}\label{subsection:interpretability_PDBR}
\begin{figure}[!htbp]
	\centering
	\includegraphics[width=0.48\textwidth]{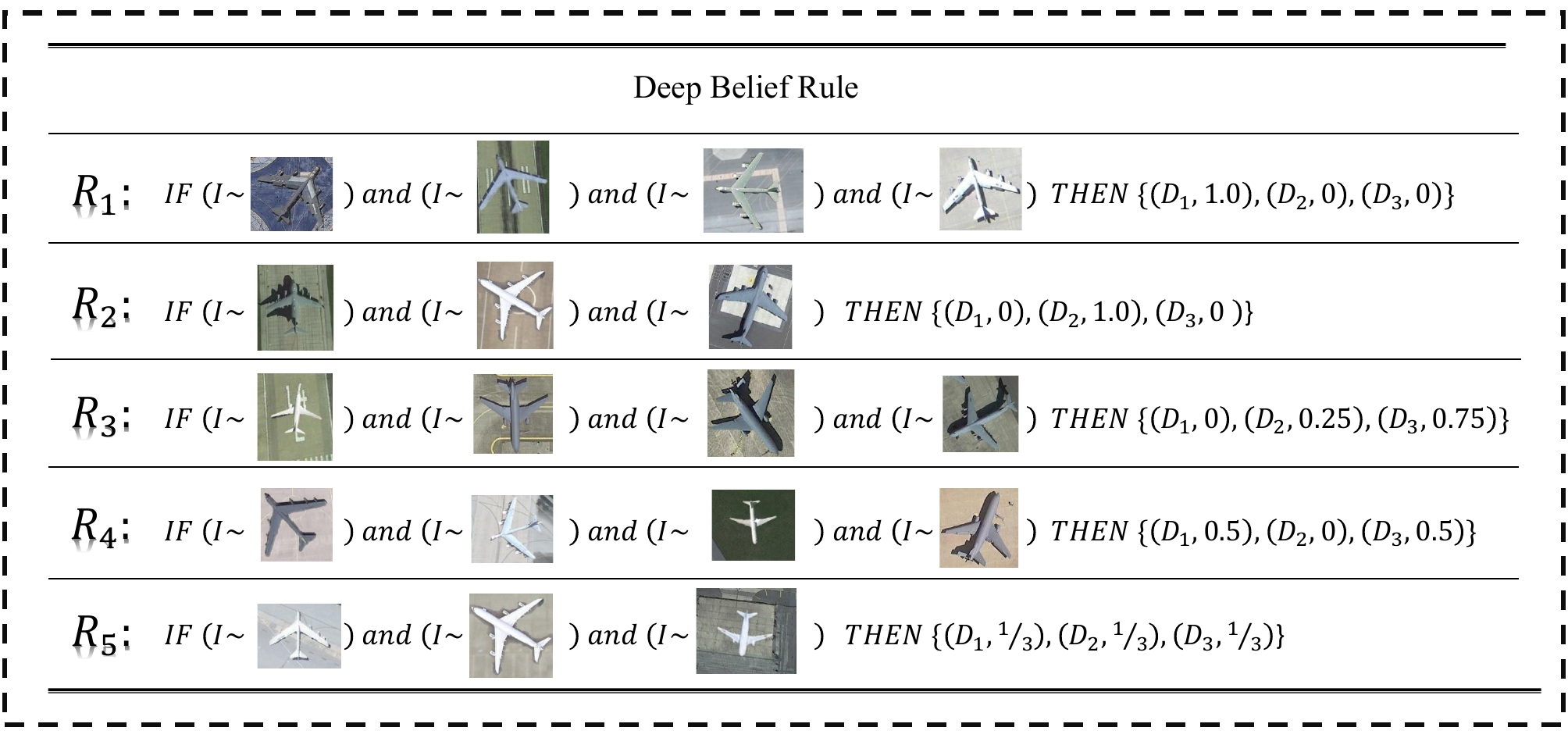}
	\caption{Example of the deep belief rule base}
	\label{fig:DBRR example}
\end{figure}

To intuitively demonstrate the structure of the proposed deep belief rules and verify their validity as a medium for interpretable classification of remote sensing images, this section presents the complete structure of the deep belief rule base with a case study. For a self-constructed remote sensing image dataset containing three types of aircraft, the deep belief rule base $\mathcal{R}$ with $N=5$ rules is obtained through the aforementioned construction process of the deep belief rule base, whose specific structure is shown in \autoref{fig:DBRR example}.

\begin{table*}[!ht]
\caption{Comparison of interpretability metrics of PDBR, DFR and HDFR on multiple remote sensing image datasets}
\label{table:PDBR_interpretability_result}
\renewcommand{\arraystretch}{1.2}
\centering
\resizebox{\textwidth}{!}{
\begin{tabular}{lccccccccccc} 
\toprule
\multirow{2}{*}{Dataset} & \multirow{2}{*}{Training samples} & \multirow{2}{*}{Classes} & \multicolumn{3}{c}{Number of rules} & \multicolumn{3}{c}{Average number of rule antecedents} & \multicolumn{3}{c}{Accuracy} \\ 
\cmidrule(lr){4-6} \cmidrule(lr){7-9} \cmidrule(lr){10-12}
 &  &  & PDBR & DFR & HDFR & PDBR & DFR & HDFR & PDBR & DFR & HDFR \\ 
\midrule
SIM-aircraft   & 1552  & 5   & 6  & 5   & 5   & \bf{18.33} & 62.00   & 40.00   & \bf{0.9871} & 0.9794 & 0.9714 \\
MTARSI         & 7508  & 20  & 26 & 20  & 20  & \bf{43.31} & 150.15  & 48.80   & \bf{0.9506} & 0.9481 & 0.9460 \\
AID            & 8000  & 30  & 37 & 30  & 30  & \bf{25.95} & 120.00  & 61.33   & \bf{0.9595} & 0.9455 & 0.9395 \\
UCM            & 1680  & 21  & 28 & 21  & 21  & 12.00          & 25.57   & \bf{6.19}  & \bf{0.9762} & 0.9643 & 0.9619 \\
RSSCN7         & 2240  & 7   & 10 & 7   & 7   & \bf{22.40} & 89.57   & 44.71   & \bf{0.9464} & 0.9357 & 0.9268 \\
FGSC-23        & 3220  & 23  & 28 & 23  & 23  & \bf{26.43} & 49.00   & 39.17   & 0.7786 & 0.7782 & \bf{0.7796} \\
FGSCR-42       & 7456  & 42  & 47 & 42  & 42  & \bf{12.68} & 62.12   & 42.57   & 0.9768 & 0.9621 & \bf{0.9781} \\
FGSRSIS-23     & 3264  & 23  & 24 & 23  & 23  & \bf{21.75} & 56.74   & 42.61   & 0.9794 & 0.9768 & \bf{0.9871} \\
\bottomrule
\end{tabular}
}
\end{table*}

The interpretability of rule-based reasoning models stems from their built-in IF-THEN rule structure, where the number of rules and the number of antecedents per rule directly affect interpretability—excessively complex structures will reduce human understanding of classification logic. In this section, by comparing PDBR with the DFR and HDFR models, we verify the interpretability advantage of PDBR from the perspectives of the number of rules and the average number of rule antecedents on the premise of ensuring similar classification performance, with comparative experiments conducted on multiple benchmark remote sensing image datasets. Meanwhile, to ensure the fairness of the experiment, all comparative tests were conducted under the condition of full annotation.

To ensure experimental fairness, parameter tuning prioritizes aligning the classification performance of all models, and then the differences in the compactness of their rule structures are analyzed. Only under this premise can the comparison of rule indicators have practical significance and reliable conclusion support. \autoref{table:PDBR_interpretability_result} presents the comparison of interpretability and performance metrics among the three models on 8 remote sensing image datasets, including the number of rules, average number of rule antecedents and classification accuracy, with all results reported in full.

It can be seen from the table that the number of rules of PDBR is slightly higher than that of DFR and HDFR, which enables more comprehensive coverage of category discriminative features; its average number of rule antecedents is significantly optimal on most datasets, e.g., only 18.33 on the SIM-aircraft dataset, far lower than 62.00 of DFR and 40.00 of HDFR. At the cost of a slight increase in the number of rules, PDBR greatly compresses the length of rule antecedents and improves the simplicity of rules. In terms of classification performance, PDBR achieves the highest accuracy on 6 datasets and ranks top three on the remaining 2, realizing a balance between performance and interpretability.

\begin{figure*}[!ht]
    \centering
    \includegraphics[width=0.76\textwidth]{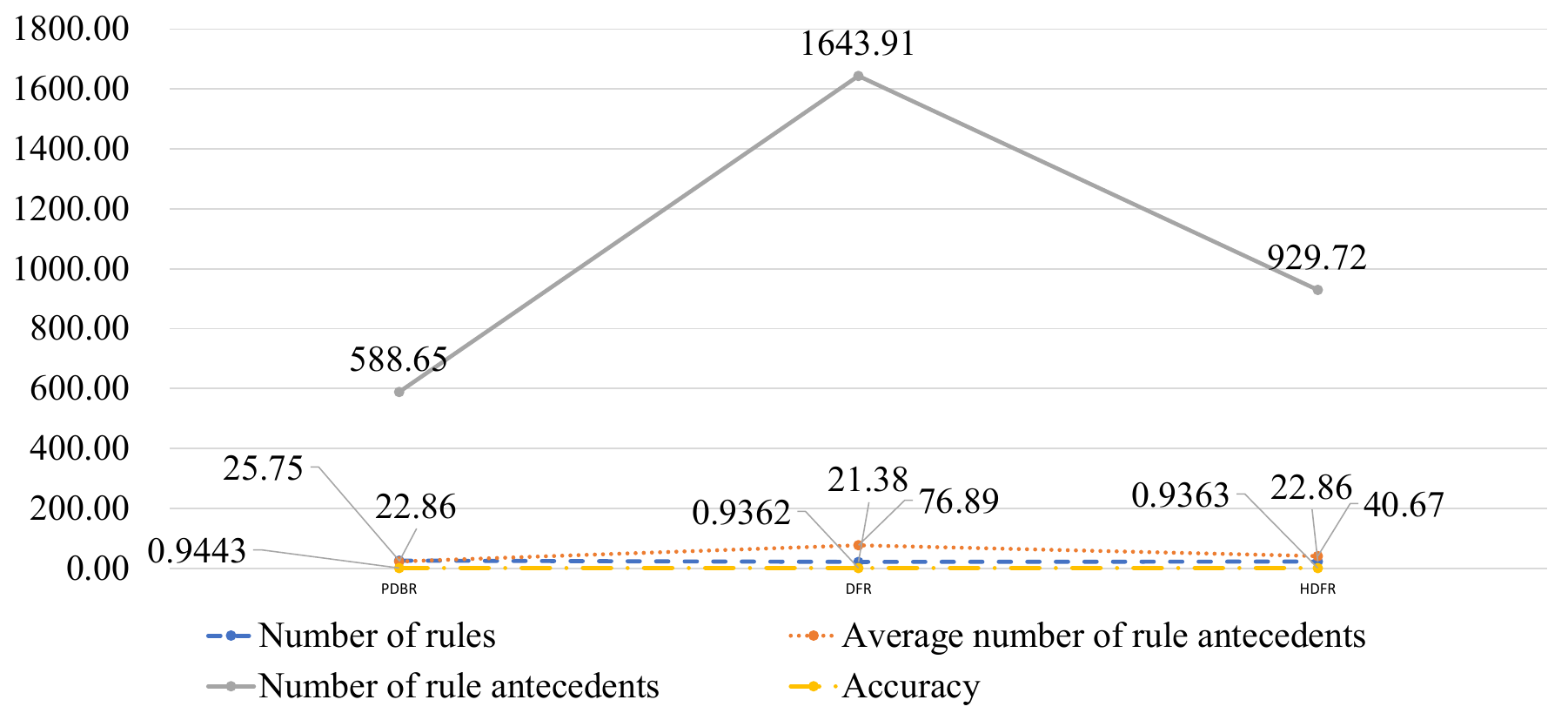}
    \caption{Comparison of average interpretability metrics of PDBR, DFR and HDFR}
    \label{fig:PDBR_interpretability}
\end{figure*}

\autoref{fig:PDBR_interpretability} visualizes the average interpretability metrics of the three models, which intuitively shows that PDBR is significantly superior to DFR and HDFR in the average number of rule antecedents and the total number of rule antecedents. Although the number of rules is slightly higher, the interpretability of the integrated rule structure is better.

The experimental results verify the significant advantages of PDBR in remote sensing image classification from both classification performance and interpretability dimensions. By optimizing the rule structure, PDBR achieves a significant improvement in model interpretability while maintaining high classification accuracy.

\begin{figure}[ht]
    \centering
    \includegraphics[width=0.46\textwidth]{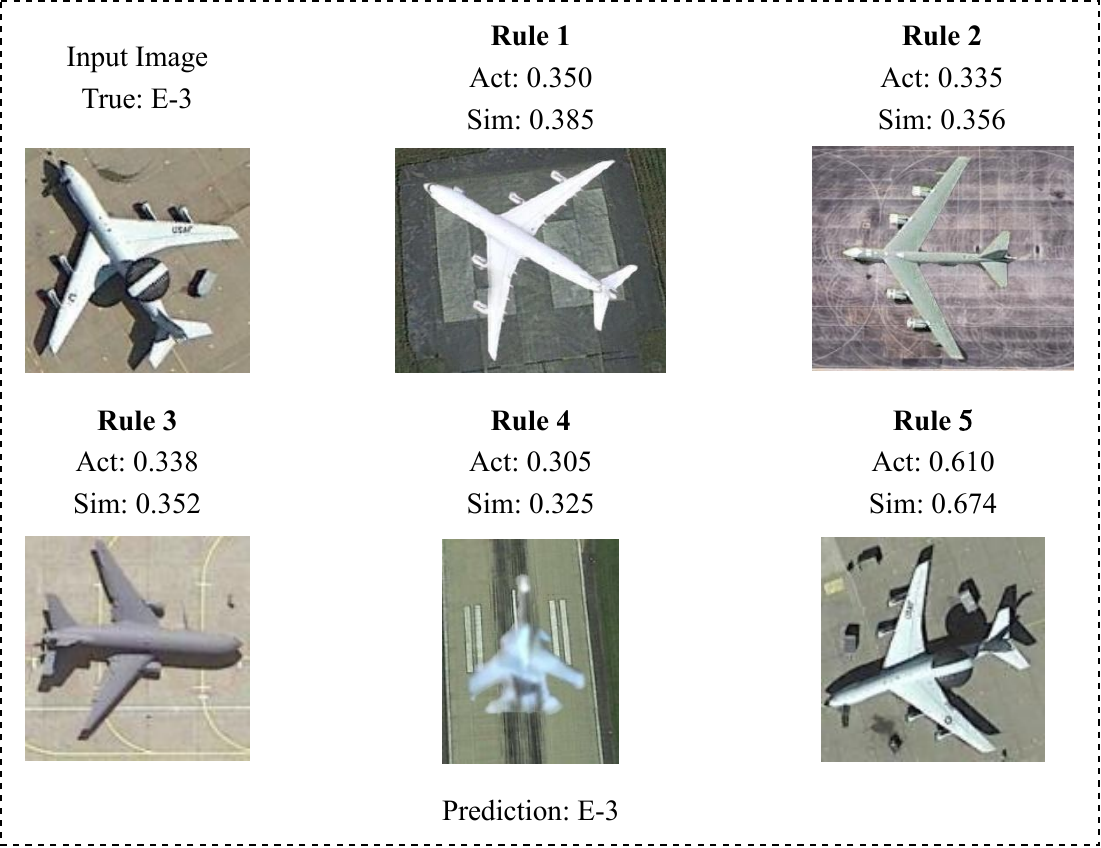}
    \caption{Example of prototype visualization}
    \label{fig:Prototype visualization}
\end{figure}

To better illustrate the interpretability of the algorithm in this paper, we selected a test image from the SIM-aircraft dataset for prototype visualization, as shown in \autoref{fig:Prototype visualization}. The figure shows input image, the representative images of the 5 rules, as well as the corresponding activation degree (Act) and similarity (Sim). The results indicate that Rule 5 has the highest activation degree and similarity, and the final model accurately predicts E-3. We presented the representative images in each rule in an intuitive manner, thereby further demonstrating that PDBR maintains the correspondence between the prototype and the image. The prototypes in the rules are the original images directly extracted from the data, which enables the knowledge to be presented in a form understandable to humans and makes the decision-making process transparent. Furthermore, we calculated that the proportion of samples on the SIM-aircraft dataset that were covered by at least one rule was 99.97\%, indicating that most of the data space can be interpreted by at least one rule.

\subsection{Comparative Experiment on Model Classification Performance}\label{subsection:Comparative Experiment of Model Classification Performance}
\begin{figure*}[ht]
    \centering
    \includegraphics[width=0.9\textwidth]{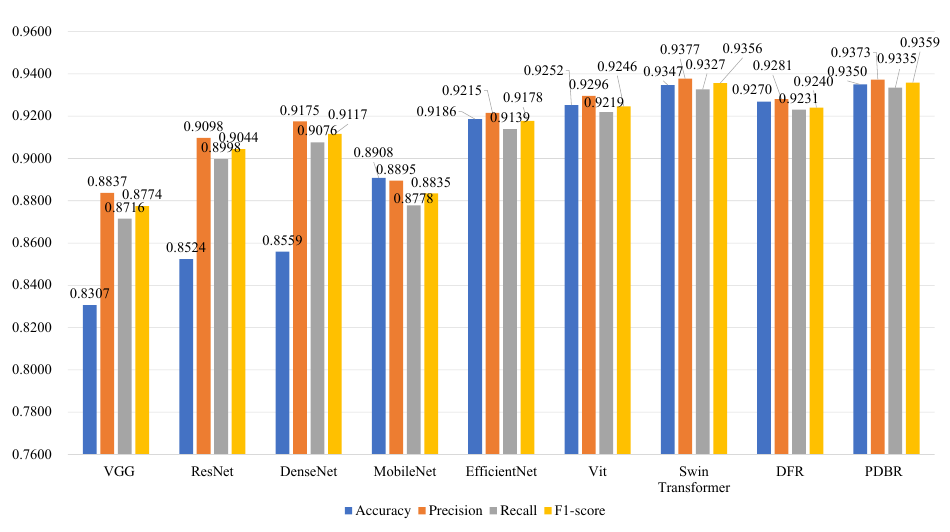}
    \caption{Bar graph of average performance of different models in five-fold cross validation experiments on multiple remote sensing image datasets}
    \label{fig:Comparative Experiment}
\end{figure*}

To comprehensively verify the effectiveness and superiority of the PDBR model in the remote sensing image classification task, we conducted a comparative experiment on model classification performance. To ensure the scientificity and fairness of the experimental results, the hyperparameters of the comparison algorithm are set according to the recommended configurations provided in its original literature. This comparison system has a wide coverage and can fully demonstrate the performance advantages of the PDBR model. As shown in \autoref{fig:Comparative Experiment}, it presents the bar charts constructed based on the average performance indicators of each model after conducting five-fold cross-validation experiments on various remote sensing image datasets. This graph visually shows the comprehensive classification performance of each model on different datasets.

It can be clearly seen from the bar graph that the average accuracy and average F1 score of our PDBR model on a variety of remote sensing image data sets are significantly higher than those of other comparison algorithms, fully demonstrating superior comprehensive classification performance. It should be noted that the feature extraction module of the PDBR model is implemented based on the pre-trained Swin Transformer network, so its classification performance is to some extent constrained by Swin Transformer. However, this feature extraction module is not fixed and cannot be replaced. In practical applications, it can be replaced with other deep learning networks with strong feature extraction capabilities according to the requirements, characteristics of the data set, and performance requirements, demonstrating good flexibility and scalability.

\subsection{Comparison with Other AL Methods}\label{subsection:comparison}
Experiments in this section are carried out from two dimensions: comparing the annotation ratios of different algorithms on the premise that the model accuracy is close to FA-PDBR, and comparing the performance-annotation cost curves under different annotation ratios. To ensure experimental fairness, all active learning algorithms adopt PDBR as the classifier, and their feature extractors are all pre-trained Swin Transformer networks. All experiments used the same initial annotation ratio of 1\%. The hyperparameters of each algorithm were set according to the recommendations in the original literature. The hyperparameters of DRAL-PDBR algorithm are consistent with those of the SIM-aircraft data set in Section \ref{subsection:case_study}. It should be noted that $K$ and $M$ are adaptive parameters, taking different values depending on the size of the dataset. However, the $K$ value is always 1\% of the number of dataset samples, and $M$ is set to 5 times the value of $K$.

\subsubsection{Comparative Experiment on Annotation Cost for Reaching FA-PDBR Performance}
To verify the ability of DRAL-PDBR to approach FA-PDBR performance with low annotation cost, comparative experiments on performance-annotation cost are conducted. The results are shown in \autoref{table:dral_comparison}, which compares the classification performance and corresponding annotation ratios of multiple algorithms on multiple remote sensing datasets. All algorithms select samples for annotation with a fixed sampling size $M$ in each iteration, so the final annotation ratio is positively linearly correlated with the number of iterations. This setting not only ensures the comparability between algorithms but also intuitively reflects the impact of iteration number on training efficiency. Although a small number of redundant samples may be introduced due to the fixed $M$, the unified strategy guarantees the experimental fairness and result repeatability.

It can be seen from the table that DRAL-PDBR can achieve performance comparable to FA-PDBR with an average annotation ratio of 35.46\% on most datasets, which significantly reduces the annotation demand compared with Random and DBAL. Its average annotation ratio is about 4.0\% and 3.0\% lower than that of Deep-QAL and AL-BHIC, respectively, showing better annotation efficiency. In terms of performance, DRAL-PDBR stably reaches or even exceeds FA-PDBR on all datasets. Especially on the SIM-aircraft and UCM datasets, it achieves exactly the same accuracy as FA-PDBR with less than 1/3 of the annotation ratio, verifying the effectiveness of its sample selection and the stability of model training.

\begin{table*}[!htbp]
\centering
\caption{Performance-Annotation Cost Comparison Results}
\label{table:dral_comparison}
\renewcommand{\arraystretch}{1.2}
\resizebox{\textwidth}{!}{
\begin{tabular}{lcccccccccccccccc}
\toprule
\multirow{2}{*}{Dataset} 
& \multicolumn{2}{c}{FA-PDBR} 
& \multicolumn{2}{c}{DRAL-PDBR} 
& \multicolumn{2}{c}{Random} 
& \multicolumn{2}{c}{DBAL} 
& \multicolumn{2}{c}{Core-Set} 
& \multicolumn{2}{c}{Deep-QAL} 
& \multicolumn{2}{c}{AL-BHIC} \\ 
\cmidrule(lr){2-15}
& Ratio & Accuracy & Ratio & Accuracy & Ratio & Accuracy & Ratio & Accuracy 
& Ratio & Accuracy & Ratio & Accuracy & Ratio & Accuracy \\ 
\midrule
SIM-aircraft & 1.0000 & 0.9974 & \bf{0.2321} & \bf{0.9974} & 0.5222 & 0.9948 & 0.4062 & 0.9948 & 0.2901 & \bf{0.9974} & 0.2901 & 0.9897 & 0.2901 & 0.9923 \\
MTARSI & 1.0000 & 0.9505 & \bf{0.2398} & 0.9506 & 0.4795 & 0.9510 & 0.4196 & 0.9467 & 0.2998 & 0.9499 & 0.2998 & \bf{0.9526} & 0.3597 & 0.9473 \\
AID & 1.0000 & 0.9565 & 0.4200 & 0.9505 & 0.6600 & \bf{0.9575} & 0.5401 & 0.9550 & 0.4200 & 0.9555 & \bf{0.3600} & 0.9540 & 0.3600 & 0.9475 \\
UCM & 1.0000 & 0.9762 & \bf{0.2859} & \bf{0.9786} & 0.5717 & 0.9667 & 0.4574 & 0.9714 & 0.3430 & 0.9690 & 0.4002 & 0.9667 & 0.3430 & 0.9738 \\
RSSCN7 & 1.0000 & 0.9554 & \bf{0.4716} & \bf{0.9625} & 0.7074 & 0.9571 & 0.6485 & 0.9482 & 0.5306 & 0.9464 & \bf{0.4716} & 0.9500 & \bf{0.4716} & 0.9482 \\
FGSC-23 & 1.0000 & 0.8012 & \bf{0.3579} & \bf{0.8087} & 0.5964 & 0.7975 & 0.4771 & 0.7913 & 0.4175 & 0.7938 & 0.4771 & 0.8000 & 0.4471 & 0.7963 \\
FGSCR-42 & 1.0000 & 0.9749 & 0.4765 & \bf{0.9775} & 0.6551 & 0.9732 & 0.5956 & 0.9748 & 0.4765 & 0.9737 & \bf{0.4169} & 0.9689 & \bf{0.4169} & 0.9716 \\
FGSRSIS-23 & 1.0000 & 0.9020 & \bf{0.3530} & 0.9044 & 0.5884 & 0.9032 & 0.4707 & 0.8983 & \bf{0.3530} & 0.8995 & \bf{0.3530} & \bf{0.9069} & 0.4119 & 0.8958 \\
\midrule
Average & 1.0000 & 0.9393 & \bf{0.3546} & \bf{0.9413} & 0.5976 & 0.9376 & 0.5019 & 0.9351 & 0.3913 & 0.9357 & 0.3836 & 0.9361 & 0.3950 & 0.9341 \\
\bottomrule
\end{tabular}
}
\begin{minipage}{1.0\textwidth}
\footnotesize Note: The Ratio in the table refers to the Annotation ratio.
\end{minipage}
\end{table*}

\subsubsection{Comparative Experiment on Performance-Annotation Cost Curves }
\begin{figure*}[!ht]
    \centering
    \subfloat[SIM-aircraft]{
        \includegraphics[width=0.48\textwidth]{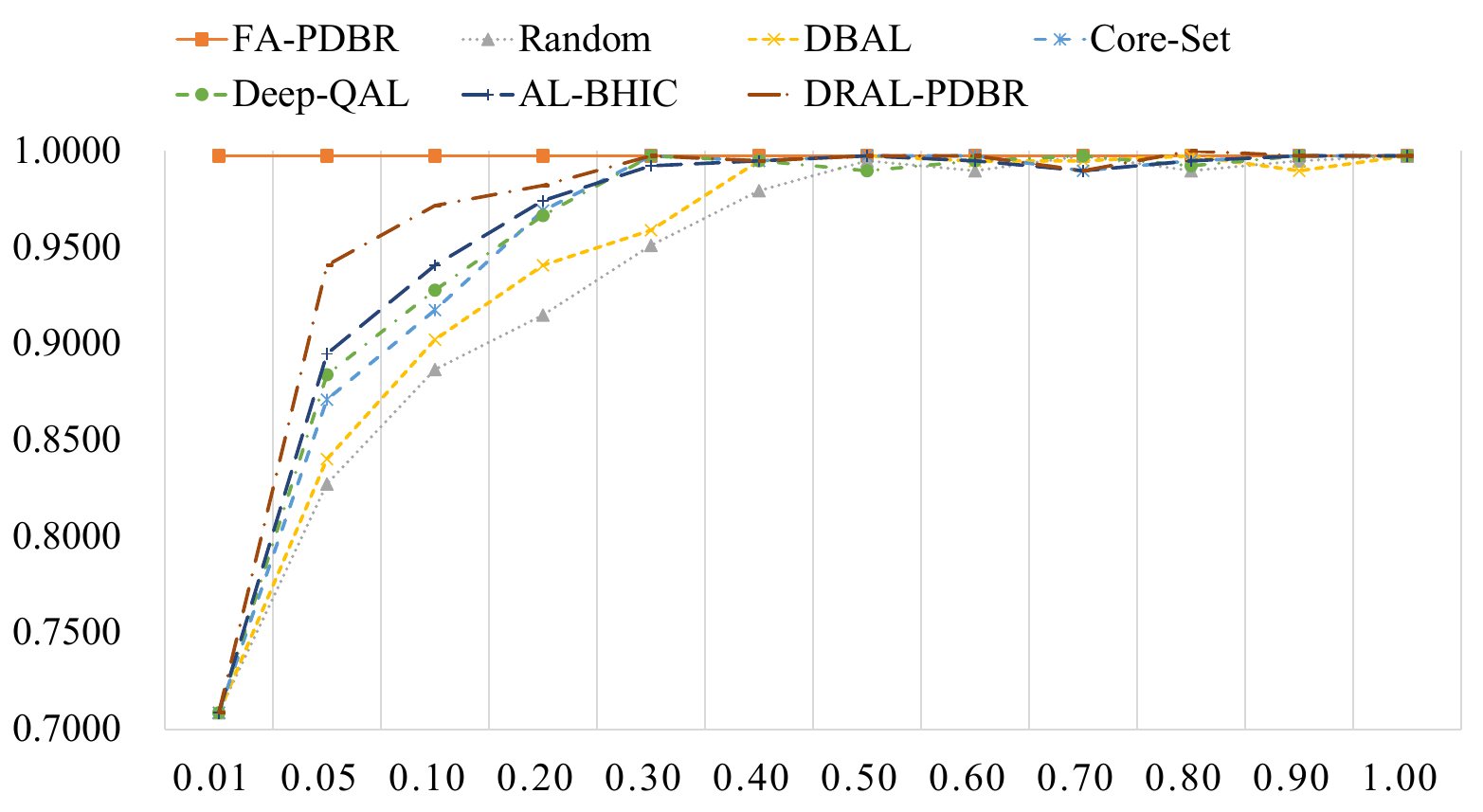}
        }
    \hfill
    \subfloat[MTARSI]{
        \includegraphics[width=0.48\textwidth]{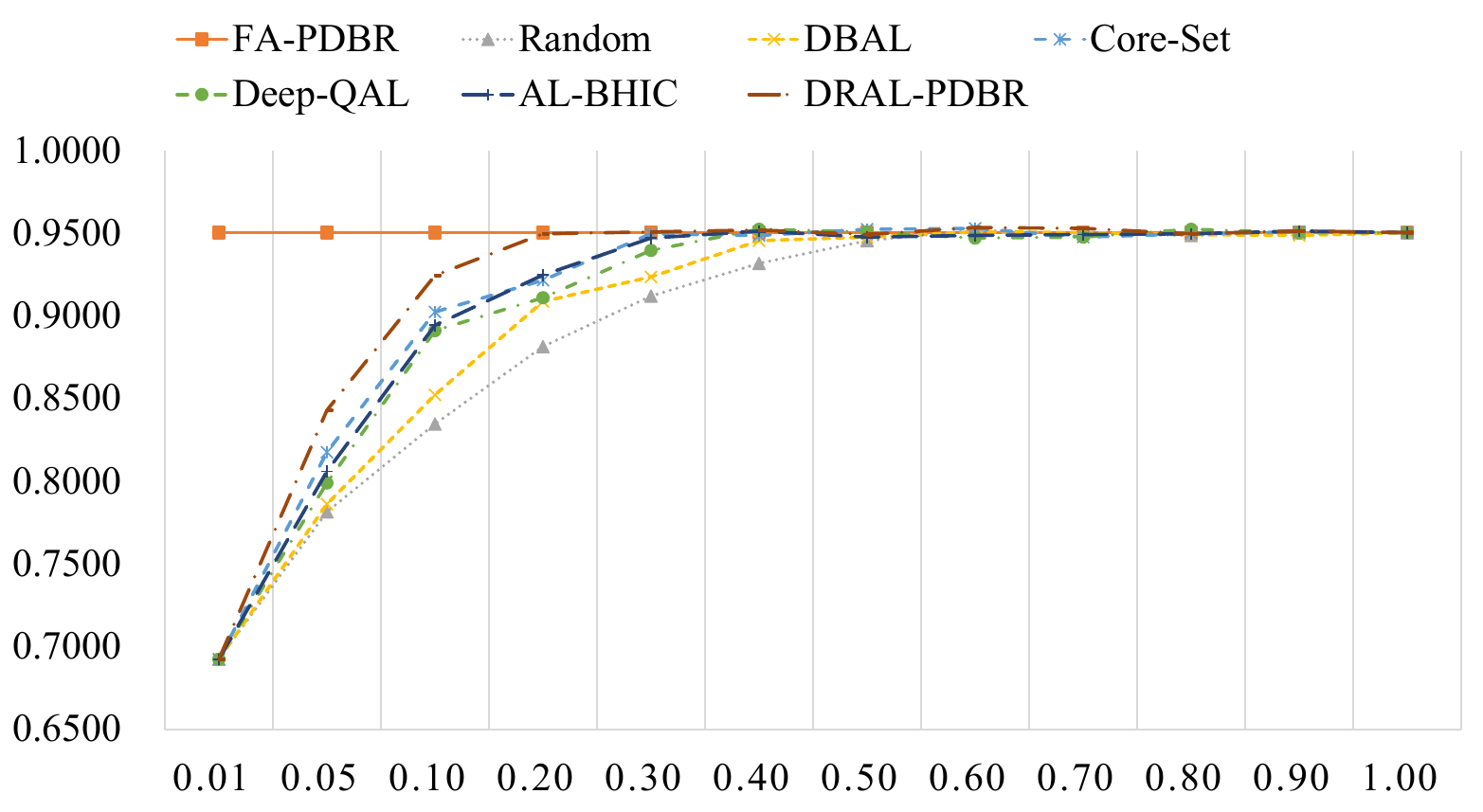}
        }

    \subfloat[AID]{
        \includegraphics[width=0.48\textwidth]{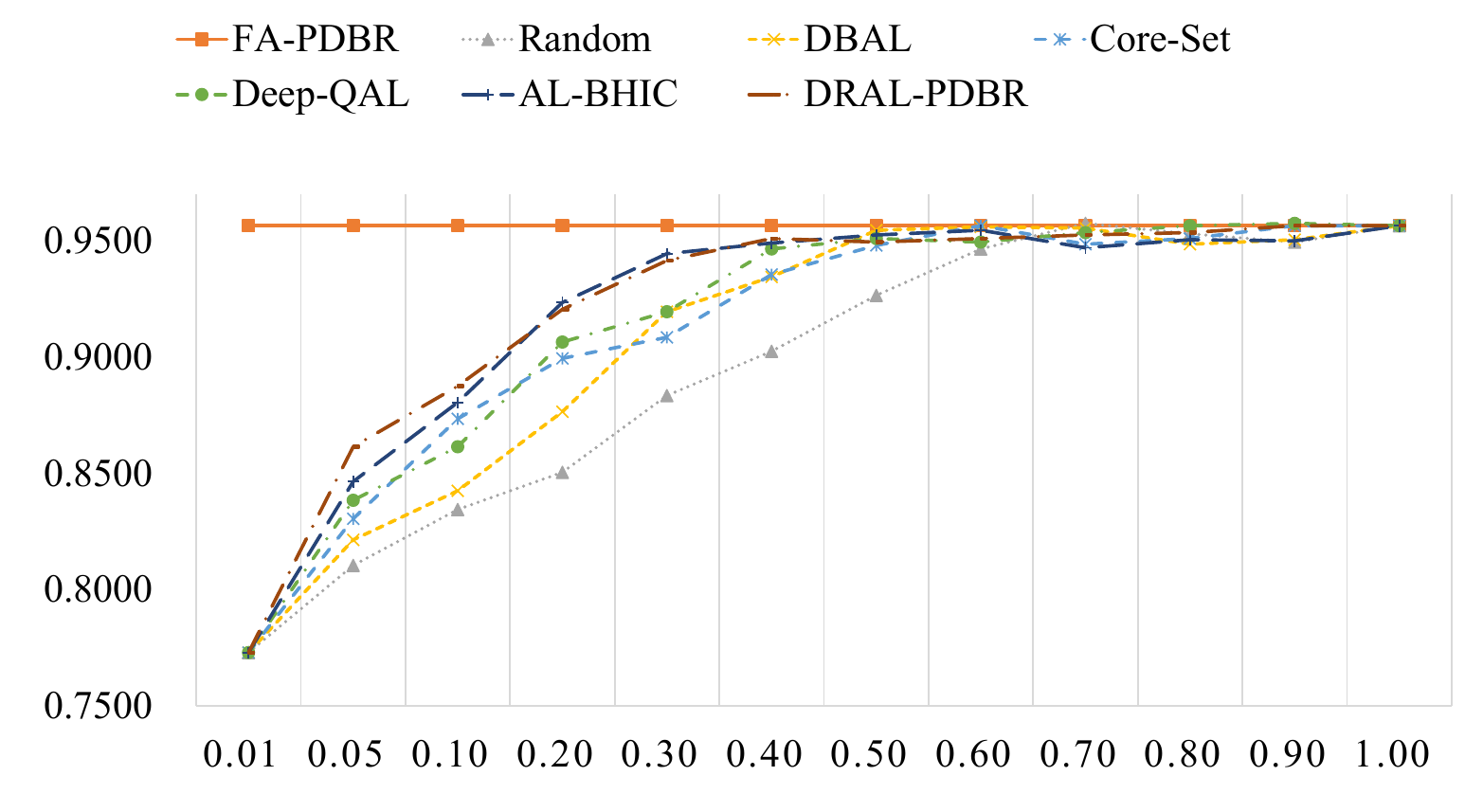}
        }
    \hfill
    \subfloat[UCM]{
        \includegraphics[width=0.48\textwidth]{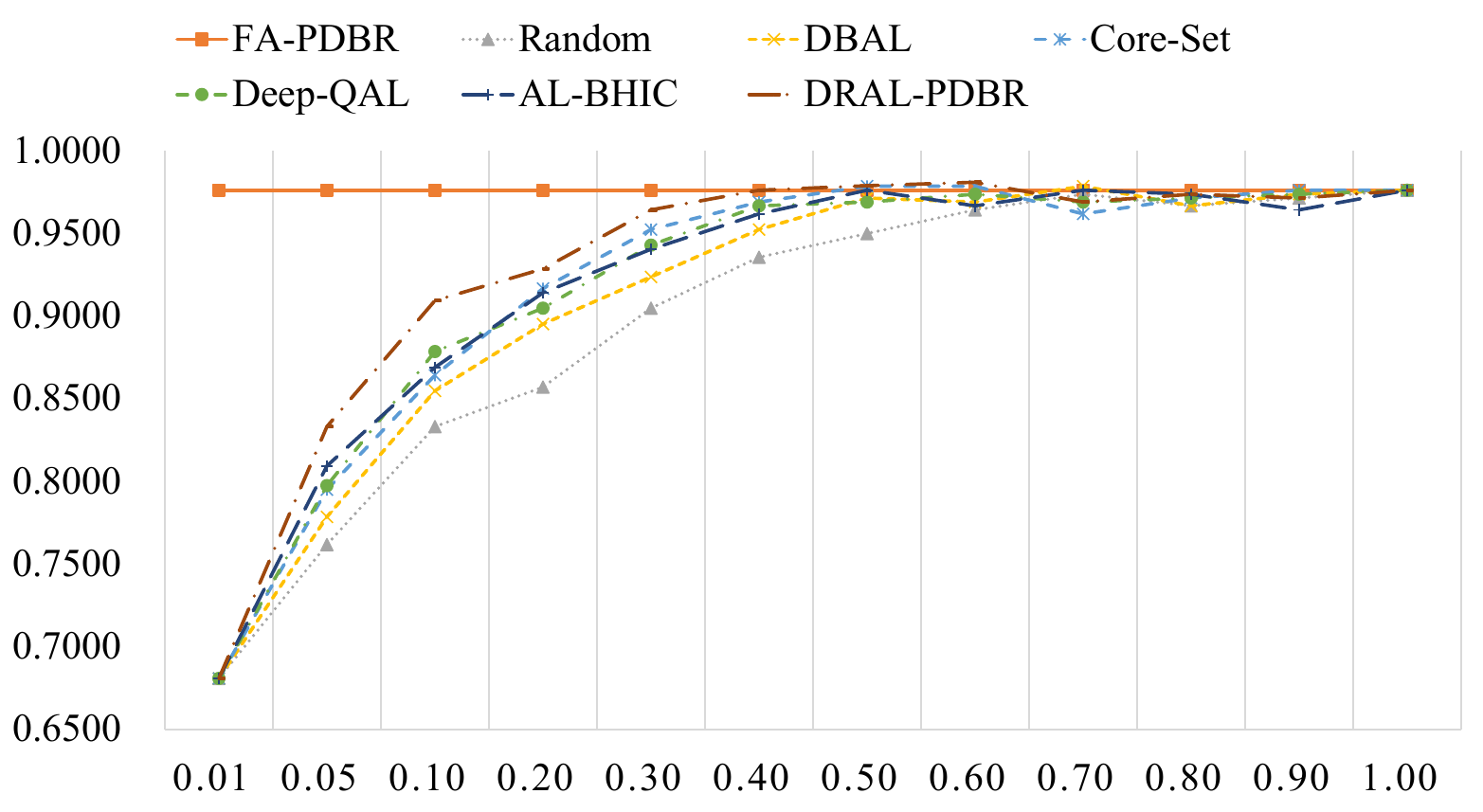}
        }

    \subfloat[RSSCN7]{
        \includegraphics[width=0.48\textwidth]{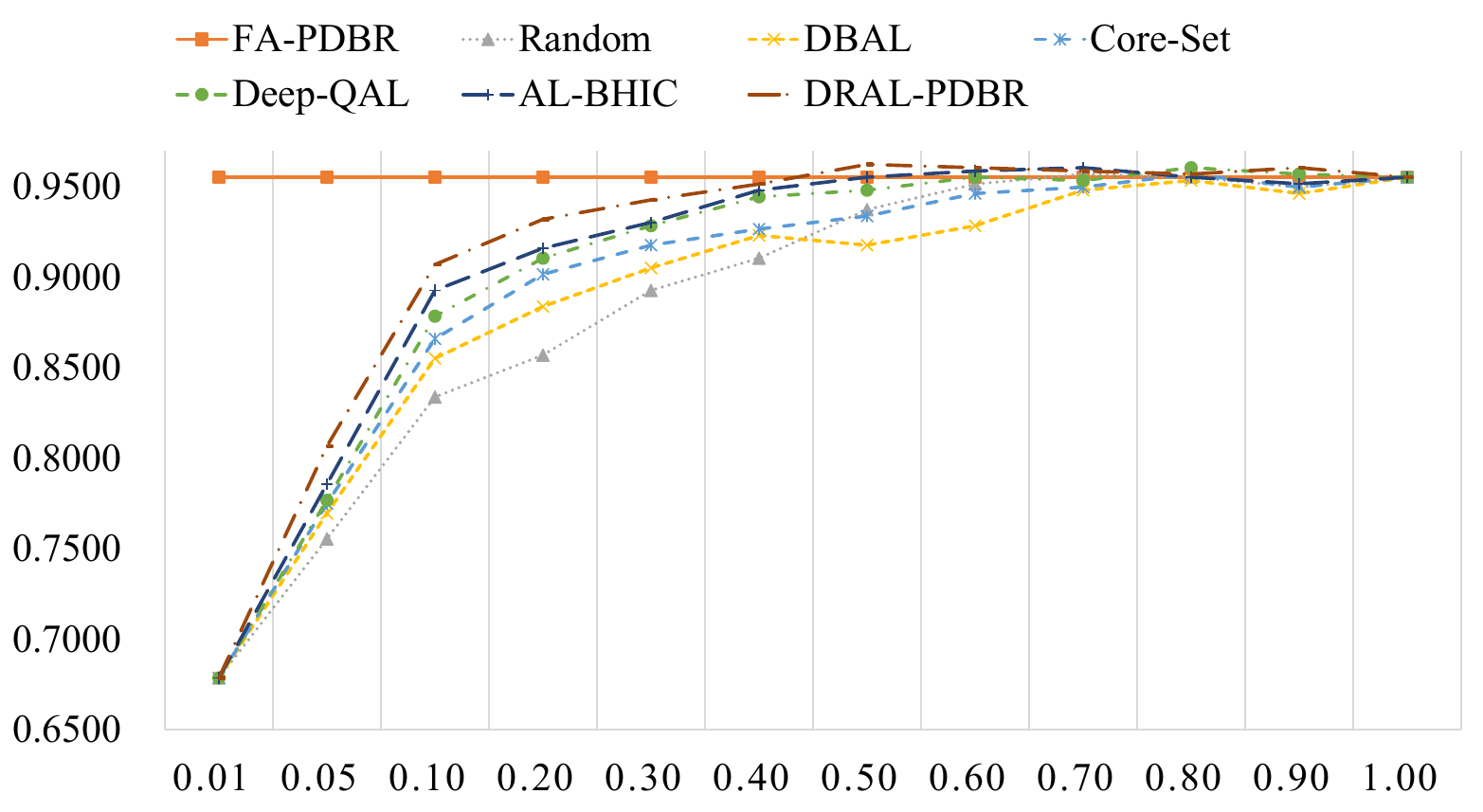}
        }
    \hfill
    \subfloat[FGSC-23]{
        \includegraphics[width=0.48\textwidth]{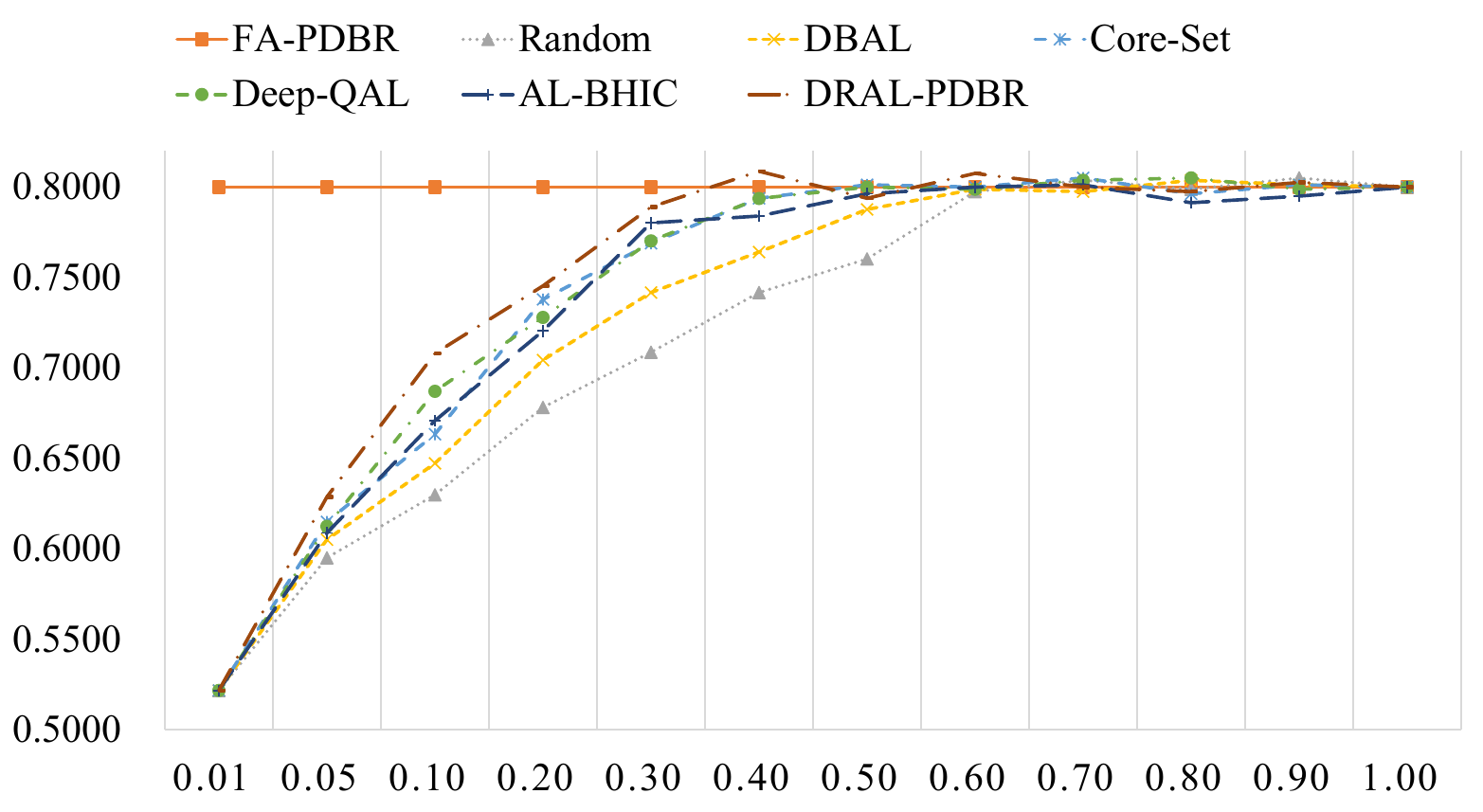}
        }

    \subfloat[FGSCR]{
        \includegraphics[width=0.48\textwidth]{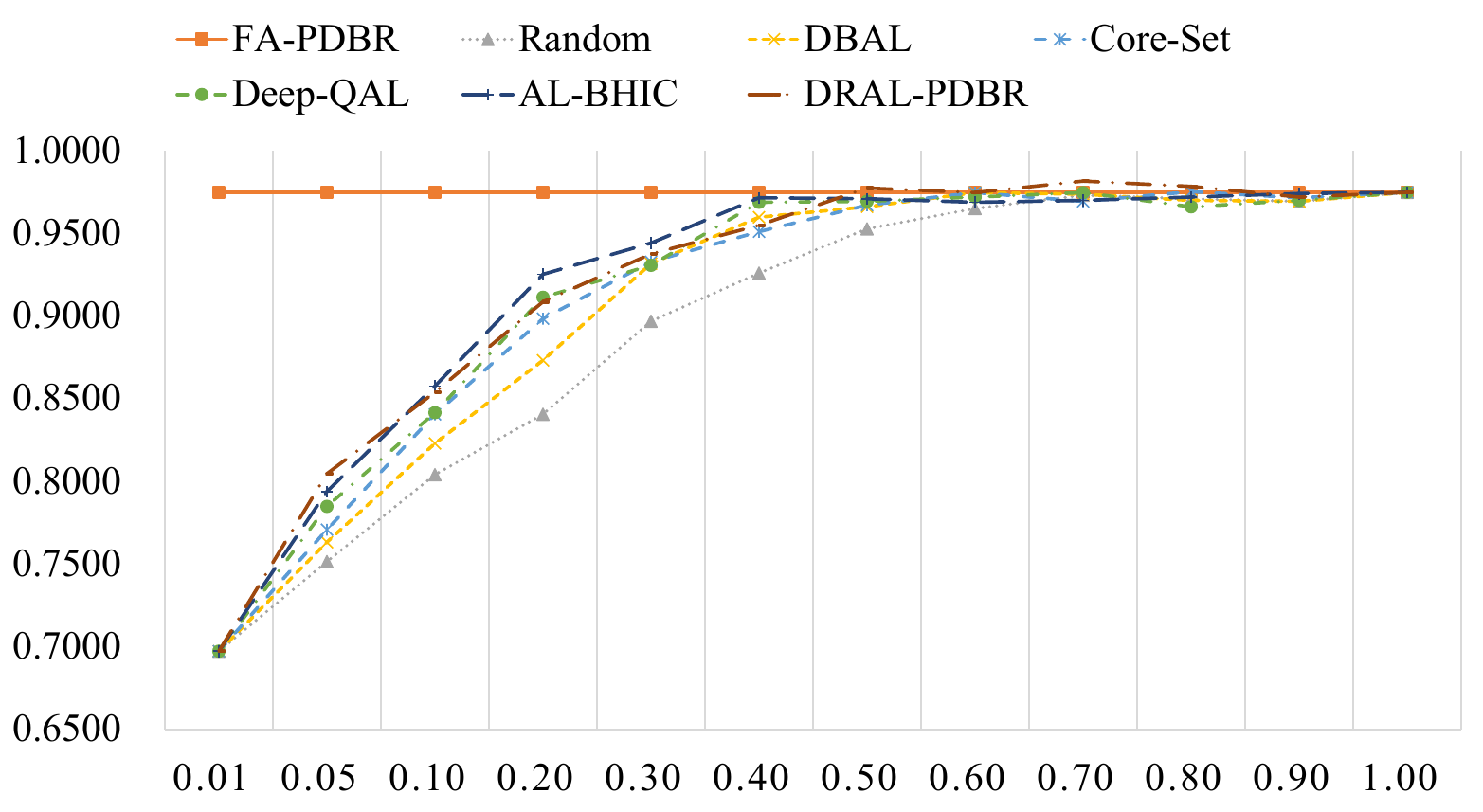}
        }
    \hfill
    \subfloat[FGSRSIS-23]{
        \includegraphics[width=0.48\textwidth]{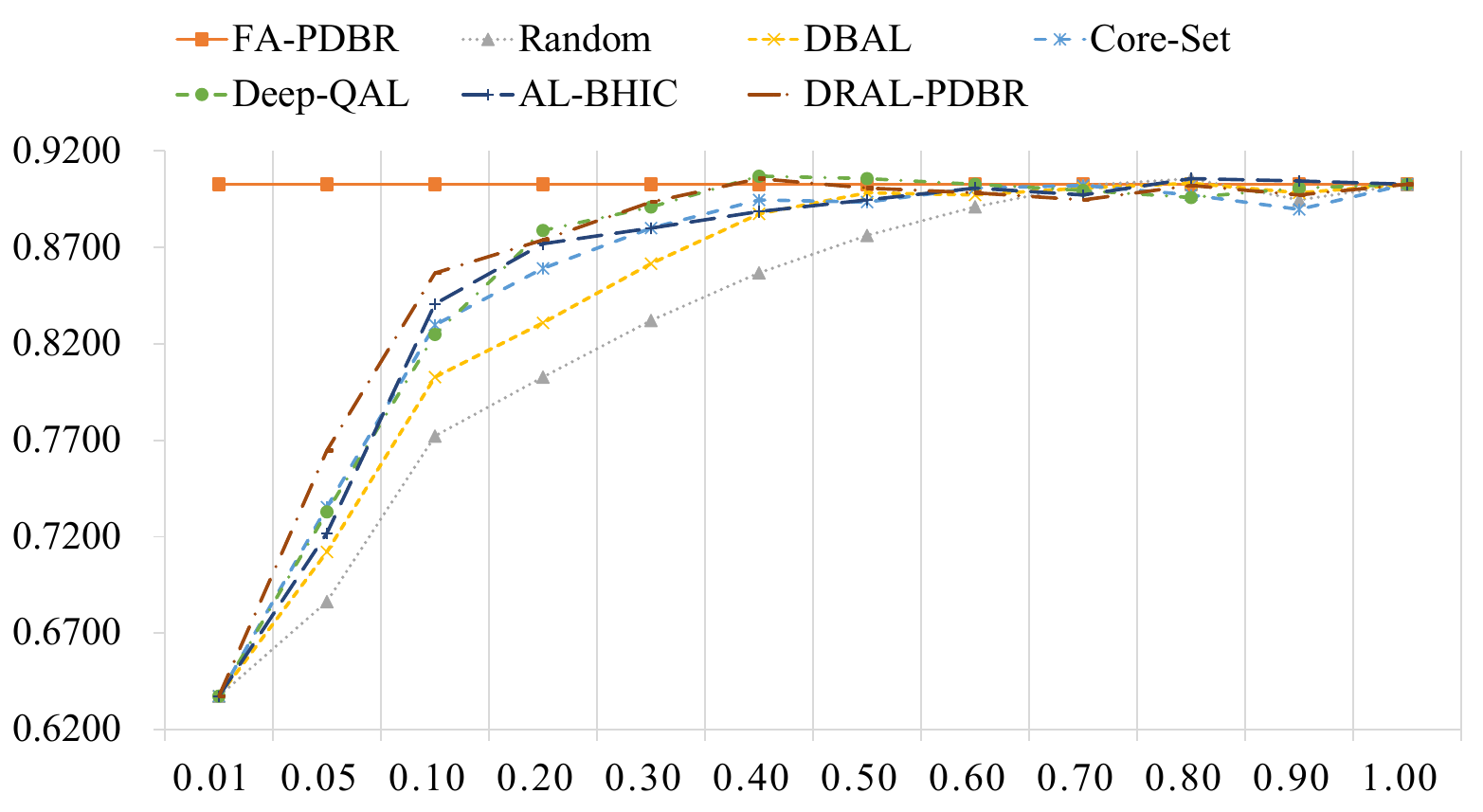}
        }
    
    \caption{Classification Accuracy-Annotation ratio curves of different active learning algorithms}
    \label{fig:experiments_performance_cost}
\end{figure*}

For an intuitive comparison of the performance of each algorithm, 12 fixed annotation ratio sampling points [0.01, 0.05, 0.1, 0.2, 0.3, 0.4, 0.5, 0.6, 0.7, 0.8, 0.9, 1.0] are set. The classification accuracy of each algorithm under different ratios is recorded, and the Accuracy-Annotation cost evolution curves are plotted to analyze the sample utilization efficiency and convergence characteristics, with the results shown in \autoref{fig:experiments_performance_cost}.

DRAL-PDBR achieves the best performance on SIM-aircraft, MTARSI, UCM, RSSCN7, FGSC-23 and FGSRSIS-23 datasets, with curves significantly higher than other algorithms, and can quickly approach FA-PDBR performance at low annotation ratios. It is slightly inferior to AL-BHIC on AID and FGSCR-42 datasets, but the gap is extremely small, and it still maintains high convergence speed and classification performance. Most importantly, at an extremely low annotation ratio of 0.05, DRAL-PDBR is significantly superior to other algorithms on all datasets. This is due to the fact that its reward function integrates a composite evaluation term reflecting PDBR classification performance and prototype diversity, making sample selection more accurate and information gain higher, and greatly improving the early learning efficiency of the model.

In general, DRAL-PDBR has strong generalization ability and stable performance in various remote sensing scenarios, which verifies the effectiveness of the active learning mechanism based on GRPO policy optimization under low annotation conditions. The framework can maintain a high level of classification performance while significantly reducing the annotation cost, and provides an efficient and practical solution for the low-annotation interpretable classification of complex remote sensing images.

\subsection{Ablation Experiment}\label{subsection:Ablation Experiment}
To assess the impact of each key module of DRAL-PDBR on the overall performance of the model, ablation experiment was designed for analysis in this section. As shown in \autoref{tab:ablation}, by constructing nine different model variants ($a$ to $i$), and gradually replacing the key modules, including prediction entropy, historical traces, diversity reward, margin reward, annotation punishment, reward strategy, PDBR base classifier, GRPO. The aim is to quantify the specific contributions of each module to the selection of samples and the improvement of classification performance. The experiment was conducted on the remote sensing image dataset MTARSI.

\begin{table}[htbp]
\centering
\caption{Ablation experiment organization table}
\label{tab:ablation}
\renewcommand{\arraystretch}{1.2}
\begin{tabular}{l c c c c c c c c c}
\toprule
Ablation models & $a$ & $b$ & $c$ & $d$ & $e$ & $f$ & $g$ & $h$ & $i$ \\
\midrule
Prediction entropy      &  & \checkmark & \checkmark & \checkmark & \checkmark & \checkmark & \checkmark & \checkmark & \checkmark \\
Historical traces        & \checkmark &  & \checkmark & \checkmark & \checkmark & \checkmark & \checkmark & \checkmark & \checkmark \\
Diversity reward        & \checkmark & \checkmark &  & \checkmark & \checkmark & \checkmark & \checkmark & \checkmark & \checkmark \\
Margin reward         & \checkmark & \checkmark & \checkmark &  & \checkmark & \checkmark & \checkmark & \checkmark & \checkmark \\
Annotation punishment      & \checkmark & \checkmark & \checkmark & \checkmark &  & \checkmark & \checkmark & \checkmark & \checkmark \\
Reward strategy & \checkmark & \checkmark & \checkmark & \checkmark & \checkmark &  & \checkmark & \checkmark & \checkmark \\
PDBR base classifier    & \checkmark & \checkmark & \checkmark & \checkmark & \checkmark & \checkmark &  & \checkmark & \checkmark \\
GRPO & \checkmark & \checkmark & \checkmark & \checkmark & \checkmark & \checkmark & \checkmark &  & \checkmark \\
\bottomrule
\end{tabular}
\end{table}

\begin{figure*}[htbp]
    \centering
    \includegraphics[width=0.8\textwidth]{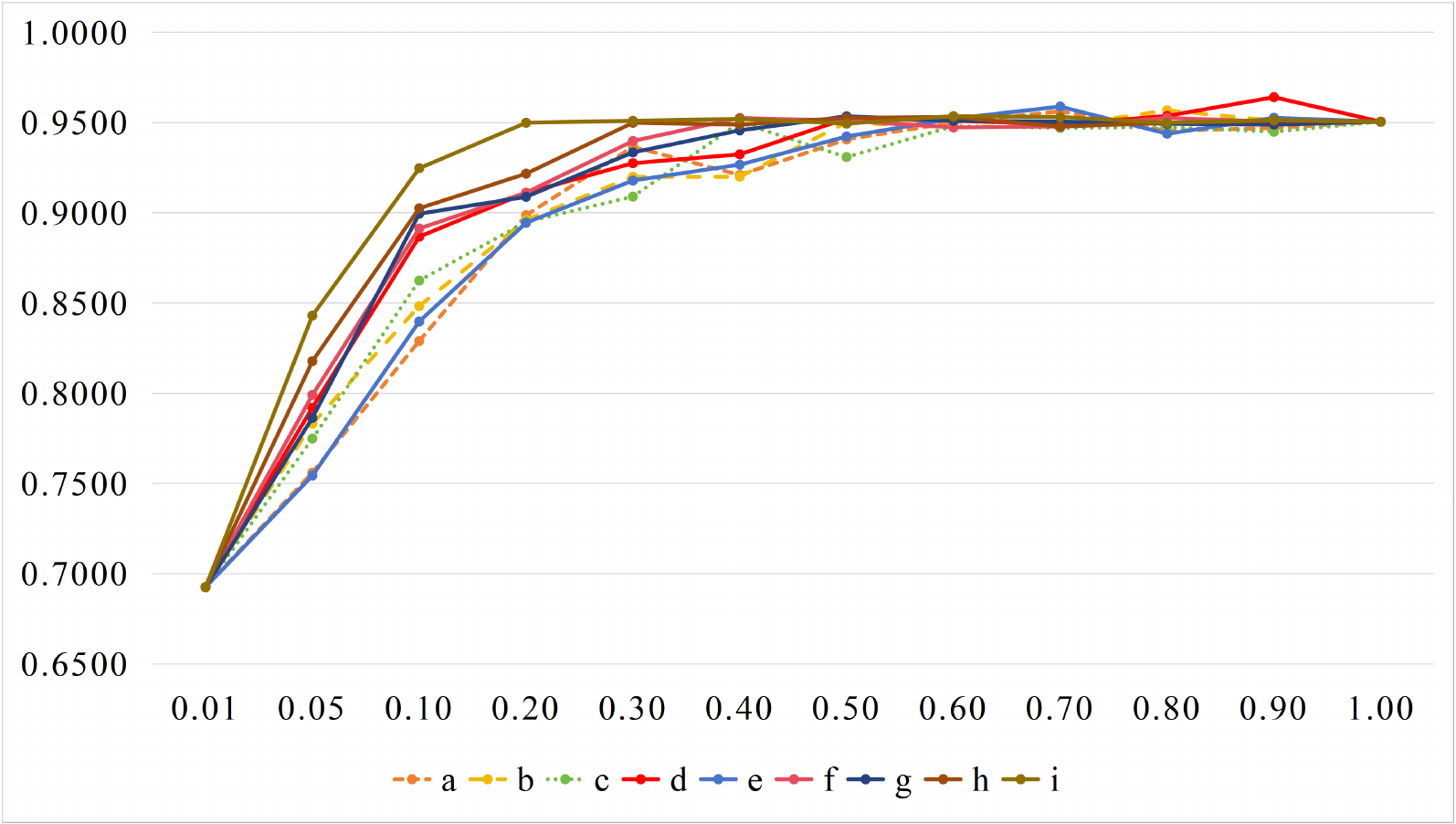}
    \caption{Classification accuracy-annotation ratio curve of nine ablation models on the MTARSI dataset}
    \label{fig:Ablation experiment}
\end{figure*}

As shown in \autoref{fig:Ablation experiment}, the classification accuracy-annotation ratio curve of nine ablation models on the MTARSI dataset is presented. Among them, the ablation model $f$ replaces the original reward strategy with the classic reward strategy based on value reward. From the characteristics of the curve, it can be seen that the replacement of the reward strategy directly leads to a significant decrease in the growth efficiency of the classification performance of ablation model $f$ on the MTARSI dataset with the increase in annotation cost, especially at low annotation ratios (5\%, 10\%), its classification performance is severely constrained. The ablation model $g$ replaces the PDBR classifier with the Swin-Transformer network. This change not only disrupts the multi-dimensional reward mechanism based on the PDBR prototype structure designed in this chapter of the reward and punishment strategy, but also prevents the performance change of the classifier from being directly and intensively reflected back to the reinforcement active learning network. Therefore, its performance evolution curve is intertwined with that of ablation model $f$ and is significantly worse than the complete model. The ablation model $h$ replaces the GRPO method with the Core-Set method. Although its performance evolution curve is overall worse than the DRAL-PDBR model, its performance on the MTARSI dataset is still significantly better than that of ablation model $f$ and ablation model $g$. This result confirms that the design of the reward function in the reinforcement active learning method directly determines the active learning effect of the model.

\subsection{Parameter Analysis}\label{subsection:parameter_analysis}
The key hyperparameters of DRAL-PDBR, including the sampling number $K$ (the number of to-be-annotated samples $M$ at each iteration step has a linear relationship with $K$, and $M$ is set to 5$\sim$10 times $K$ in experiments) and the number of candidate action groups $G$, have a significant impact on the model performance and learning efficiency. To quantitatively evaluate their regulatory effects, a parameter analysis experiment is conducted on the MTARSI to verify the influence law of hyperparameters on the model one by one.

\subsubsection{Analysis of the Impact of Sampling Number $K$ on Model Performance}
$K$ controls the number of samples involved in candidate comparison in each round of active learning, and together with $M$, it determines the information acquisition scale and sample update rate of the model, which is a core parameter affecting the convergence speed and classification performance of the model. A small $K$ results in limited effective information for each round of model update, leading to slow performance improvement and unstable convergence. An excessively large $K$ enables the model to improve performance rapidly in the initial stage, but the performance tends to saturate due to redundant sample selection in the later stage, and also increases the computational burden and reduces the overall training efficiency.

\begin{table*}[!ht]
\centering
\caption{Performance of DRAL-PDBR on the MTARSI dataset with different $K$ values}
\label{table:param_K_MTARSI}
\renewcommand{\arraystretch}{1.2}
\resizebox{\textwidth}{!}{
\begin{tabular}{lcccccc} 
\toprule
$K$(proportion)$^*$ & Total iterations & Annotation ratio & Accuracy & Total training time/s & Avg. training time of sample selector/s & Avg. sampling time/s  \\ 
\midrule
37(0.005) & 7     & 0.2366 & 0.9494 & 5338    & 19.2616    & 0.0283         \\
75(0.01)  & 4     & 0.2398 & 0.9505 & 3927    & 26.8941    & 0.0554         \\
150(0.02) & 2     & 0.2398 & 0.9526 & 2444    & 27.4525    & 0.0316         \\
375(0.05) & 1     & 0.3496 & 0.9494 & 1477    & 30.1967    & 0.0323         \\
750(0.1)  & 1     & 0.6925 & 0.9531 & 1502    & 34.1078    & 0.0397         \\
\toprule
\end{tabular}
}
\vspace{3pt}
\begin{minipage}{1.0\textwidth}
\footnotesize *$K$ is the number of samples selected per candidate action group during training, the proportion of samples selected in each round of active learning relative to the training set is in parentheses.
\end{minipage}
\end{table*}

\begin{table*}[!htbp]
\centering
\caption{Performance of DRAL-PDBR on the MTARSI dataset with different $G$ values}
\label{table:param_G_MTARSI}
\renewcommand{\arraystretch}{1.2}
\resizebox{\textwidth}{!}{
\begin{tabular}{ccccccc} 
\toprule
$G$ & Total iterations & Annotation ratio & Accuracy  & Total training time/s & Avg. training time of sample selector/s & Avg. sampling time/s  \\ 
\midrule
4     & 4     & 0.2398 & 0.9499 & 3841 & 18.3239 & 0.0302 \\
6     & 3     & 0.1798 & 0.9483 & 3146 & 19.1762 & 0.0292 \\
8     & 3     & 0.1798 & 0.9515 & 3207 & 24.5371 & 0.0696 \\
10    & 4     & 0.2398 & 0.9531 & 3936 & 39.6589 & 0.0316 \\
12    & 3     & 0.1798 & 0.9505 & 3389 & 34.4672 & 0.0694 \\
14    & 3     & 0.1798 & 0.9526 & 3846 & 57.7342 & 0.0554 \\
\toprule
\end{tabular}
}
\end{table*}

\begin{figure*}[!ht]
    \centering
    \includegraphics[width=0.76\textwidth, height=8.5cm]{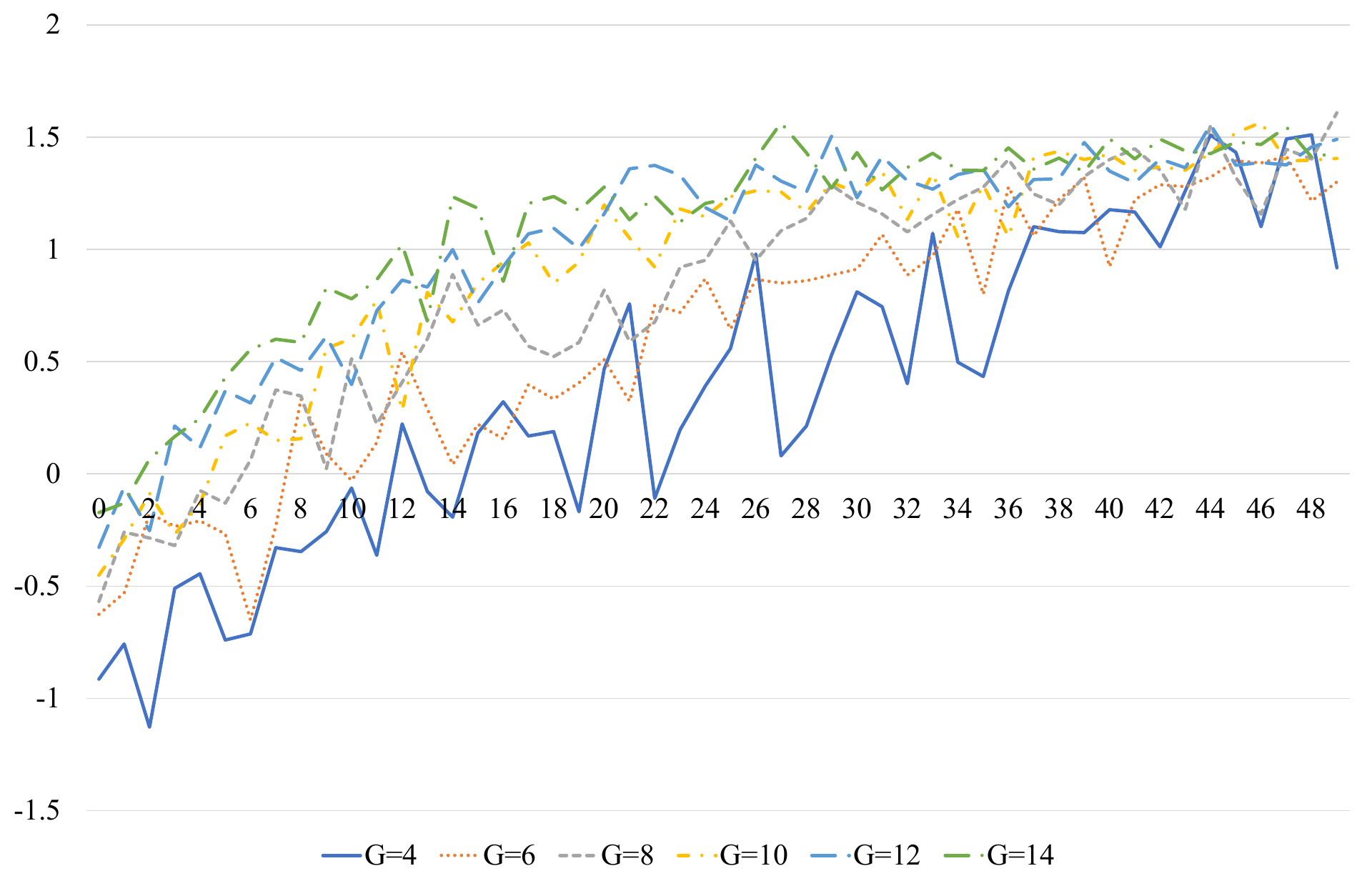}
    \caption{Group mean reward curves of DRAL-PDBR at T=1 with different G values on the MTARSI dataset}
    \label{fig:MTARSI_mean_reward}
\end{figure*}

\autoref{table:param_K_MTARSI} shows that $K$ has a significant regulatory effect on the model performance and efficiency on the MTARSI dataset: as $K$ increases, the model's performance improves faster in the initial stage, and the performance tends to saturate with a sharp increase in annotation ratio after exceeding the threshold. When $K=37$, the model requires 7 iterations to converge, with a total training time of 5338s and extremely low efficiency. When $K=75\sim150$, the model converges in only 2$\sim$4 iterations, the annotation ratio is controlled at 0.2398, and the accuracy reaches 0.9505$\sim$0.9526, close to the performance of full annotation with the optimal computational efficiency. A further increase in $K$ reduces the number of iterations but causes a sharp rise in the annotation ratio, which violates the core goal of low annotation cost. The time complexity of the sample selector for sampling is $O(1)$, so its sampling time is negligible. Experimental results show that when the sampling number accounts for 1\%$\sim$2\% of the training set on the MTARSI dataset, DRAL-PDBR achieves the optimal balance among performance, convergence speed and annotation efficiency.

\subsubsection{Analysis of the Impact of Number of Candidate Action Groups $G$ on Model Performance}

$G$ determines the number of action candidates generated by the DRAL-based sample selector in each round of policy optimization, which directly affects the search breadth and optimization stability of the policy. A small $G$ limits the sample selection space, leading to localized policy updates and difficulty in exploring potential high-value sample regions. An excessively large $G$ weakens the difference between candidate actions and causes a dilution effect of reward signals, which affects the validity of policy gradients. At the same time, it greatly increases the training time of the sample selector and reduces the overall efficiency.

As show in \autoref{table:param_G_MTARSI} and \autoref{fig:MTARSI_mean_reward}, the regulatory law of $G$ is clear on the MTARSI dataset: when $G=4/6$, the training time of the sample selector is low (18$\sim$19s), but the reward curves do not fully converge before $t=50$ due to insufficient policy search space, and the accuracy is only 0.9483$\sim$0.9499 with poor performance. When $G=8/10$, the model converges in only 3$\sim$4 iterations with the optimal accuracy of 0.9515$\sim$0.9531; the training time of the sample selector increases slightly to 24$\sim$39s, and the reward curves stabilize and converge in a small number of steps. The policy can effectively find the optimal sample selection policy $\pi_{\theta}^{*1}$, achieving a balance between exploration sufficiency and computational efficiency. When $G\geq12$, there is no significant improvement in the convergence of the reward curves, but the training time of the sample selector surges by 34\%$\sim$130\%, the total training time rises to 3389$\sim$3846s, and the policy optimization efficiency is greatly reduced.

In summary, when $G$ is set to 8$\sim$10 on the MTARSI dataset, DRAL-PDBR can ensure stable policy convergence while achieving the optimal classification performance and training efficiency, which is the optimal hyperparameter value for this dataset.

\subsection{Runtime Analysis}\label{subsection:runtime_analysis}
To evaluate the practical usability and running efficiency of DRAL-PDBR, runtime analysis experiments were conducted on multiple remote sensing image datasets with unified hyperparameters and the same hardware configuration (Intel(R) Xeon(R) Gold 6148 CPU @ 2.40GHz, 128GB memory, NVIDIA GeForce RTX 5080 GPU) to ensure fair and comparable results. The experimental efficiency metrics were averaged over all iteration steps $T$, and the results are shown in \autoref{table:dral_runtime}.

\begin{table*}[!htbp]
\centering
\caption{Average runtime results of main modules of DRAL-PDBR in training and testing phases}
\label{table:dral_runtime}
\renewcommand{\arraystretch}{1.2}
\resizebox{\textwidth}{!}{
\begin{tabular}{lccccc} 
\toprule
Dataset       & PDBR training time/s & Avg. image inference time/ms & Sample selector training time/s & Sampling time/ms & Total training time/s  \\ 
\midrule
SIM-aircraft & 55.6269       & 1.03           & 10.1851       & 32.03          & 3041     \\
MTARSI       & 69.3306       & 0.44           & 26.8941       & 30.06          & 3927     \\
AID          & 90.6237       & 6.85           & 48.0684       & 61.98          & 6397     \\
UCM          & 56.4473       & 1.98           & 13.3631       & 29.29          & 3707     \\
RSSCN7       & 61.5718       & 0.26           & 29.4851       & 34.56          & 6687     \\
FGSC-23      & 61.7196       & 0.30           & 21.2044       & 54.78          & 4659     \\
FGSCR-42     & 82.2069       & 0.60           & 38.9892       & 88.23          & 6046     \\
FGSRSIS-23   & 58.5948       & 0.24           & 20.4325       & 34.76          & 7126     \\
\toprule
\end{tabular}
}
\end{table*}

The experimental results demonstsrate that DRAL-PDBR achieves excellent running efficiency: the PDBR-based interpretable classifier has a training time of 55$\sim$90 s and a per-image inference time of less than 7 ms, meeting the real-time requirements of remote sensing image classification. The DRAL-based sample selector has a training time of 10$\sim$48 s and a sampling time of less than 100 ms, which is much lower than the training time of the PDBR and has a slight impact on the overall efficiency. Even for large datasets such as AID and FGSCR-42, the computational burden of the sample selector remains manageable. The total training time of the framework ranges from 3000 to 7000 s on all datasets. In summary, DRAL-PDBR achieves favorable running efficiency and scalability while ensuring classification performance and annotation efficiency.

\section{Conclusion}\label{section:conclusion}
To address the issues of poor interpretability and unreliable model performance under label scarcity in the trustworthiness construction of deep learning-based remote sensing image classification models, this study focuses on designing a interpretable classification model that can simultaneously balance classification performance, interpretability, and annotation cost. We propose a interpretable remote sensing image classification framework DRAL-PDBR integrating DRAL and belief rule, where an interpretable image classification process is constructed via PDBR to build a more reliable remote sensing image classification model. Meanwhile, the DRAL method is leveraged to iteratively search for optimal sample selection strategies, achieving classification performance equivalent to that of fully labeled samples with limited labeled samples. Experimental results demonstrate that the proposed method significantly reduces annotation costs while ensuring classification performance, and exhibits distinct advantages in model interpretability. Furthermore, this framework features remarkable computational efficiency: the sample selector module incurs only a low additional computational overhead, and the increase in overall computational cost is controllable.

Nevertheless, we acknowledge that the current experimental framework, which uses ground-truth labels to simulate expert annotation, does not account for label noise and inter-expert disagreement. While this follows standard practice in active learning research, we recognize its limitation for real-world deployment. In future work, we plan to incorporate noise-robust learning mechanisms and multi-expert belief fusion strategies to address these challenges.
\bibliographystyle{IEEEtran}
\bibliography{reference}

@article{zhang2018visual,
  title={Visual interpretability for deep learning: a survey},
  author={Zhang, Quan-shi and Zhu, Song-Chun},
  journal={Frontiers of Information Technology \& Electronic Engineering},
  volume={19},
  number={1},
  pages={27--39},
  year={2018},
  publisher={Springer}
}

@article{gu2020semi,
  title={A semi-supervised deep rule-based approach for complex satellite sensor image analysis},
  author={Gu, Xiaowei and Angelov, Plamen P and Zhang, Ce and Atkinson, Peter M},
  journal={IEEE Transactions on Pattern Analysis and Machine Intelligence},
  volume={44},
  number={5},
  pages={2281--2292},
  year={2020},
  publisher={IEEE}
}

@article{schmarje2021survey,
  title={A survey on semi-, self-and unsupervised learning for image classification},
  author={Schmarje, Lars and Santarossa, Monty and Schr{\"o}der, Simon-Martin and Koch, Reinhard},
  journal={IEEE Access},
  volume={9},
  pages={82146--82168},
  year={2021},
  publisher={IEEE}
}

@article{huang2022survey,
  title={A survey of self-supervised and few-shot object detection},
  author={Huang, Gabriel and Laradji, Issam and Vazquez, David and Lacoste-Julien, Simon and Rodriguez, Pau},
  journal={IEEE Transactions on Pattern Analysis and Machine Intelligence},
  volume={45},
  number={4},
  pages={4071--4089},
  year={2022},
  publisher={IEEE}
}

@article{song2023comprehensive,
  title={A comprehensive survey of few-shot learning: Evolution, applications, challenges, and opportunities},
  author={Song, Yisheng and Wang, Ting and Cai, Puyu and Mondal, Subrota K and Sahoo, Jyoti Prakash},
  journal={ACM Computing Surveys},
  volume={55},
  number={13s},
  pages={1--40},
  year={2023},
  publisher={ACM New York, NY}
}

@article{zhang2017mixup,
  title={{Mixup}: Beyond empirical risk minimization},
  author={Zhang, Hongyi and Cisse, Moustapha and Dauphin, Yann N and Lopez-Paz, David},
  journal={arXiv preprint arXiv:1710.09412},
  year={2017}
}

@article{liu2024review,
  title={A review of self-supervised, generative, and few-shot deep learning methods for data-limited magnetic resonance imaging segmentation},
  author={Liu, Zelong and Kainth, Komal and Zhou, Alexander and Deyer, Timothy W and Fayad, Zahi A and Greenspan, Hayit and Mei, Xueyan},
  journal={NMR in Biomedicine},
  volume={37},
  number={8},
  pages={e5143},
  year={2024},
  publisher={Wiley Online Library}
}

@inproceedings{gal2017deep,
  title={Deep bayesian active learning with image data},
  author={Gal, Yarin and Islam, Riashat and Ghahramani, Zoubin},
  booktitle={International {Conference} on {Machine Learning}},
  pages={1183--1192},
  year={2017},
  organization={PMLR}
}

@article{sener2017active,
  title={Active learning for convolutional neural networks: A core-set approach},
  author={Sener, Ozan and Savarese, Silvio},
  journal={arXiv preprint arXiv:1708.00489},
  year={2017}
}

@article{ash2019deep,
  title={Deep batch active learning by diverse, uncertain gradient lower bounds},
  author={Ash, Jordan T and Zhang, Chicheng and Krishnamurthy, Akshay and Langford, John and Agarwal, Alekh},
  journal={arXiv preprint arXiv:1906.03671},
  year={2019}
}

@article{zhu2017generative,
  title={Generative adversarial active learning},
  author={Zhu, Jia-Jie and Bento, Jos{\'e}},
  journal={arXiv preprint arXiv:1702.07956},
  year={2017}
}

@article{casanova2020reinforced,
  title={Reinforced active learning for image segmentation},
  author={Casanova, Arantxa and Pinheiro, Pedro O and Rostamzadeh, Negar and Pal, Christopher J},
  journal={arXiv preprint arXiv:2002.06583},
  year={2020}
}

@article{patel2024active,
  title={Active learning-based hyperspectral image classification: A reinforcement learning approach},
  author={Patel, Usha and Patel, Vibha},
  journal={The Journal of Supercomputing},
  volume={80},
  number={2},
  pages={2461--2486},
  year={2024},
  publisher={Springer Nature BV}
}

@inproceedings{wang2020deep,
  title={Deep reinforcement active learning for medical image classification},
  author={Wang, Jingwen and Yan, Yuguang and Zhang, Yubing and Cao, Guiping and Yang, Ming and Ng, Michael K},
  booktitle={International Conference on Medical Image Computing and Computer-Assisted Intervention},
  pages={33--42},
  year={2020},
  organization={Springer}
}

@article{gu2018semi,
  title={Semi-supervised deep rule-based approach for image classification},
  author={Gu, Xiaowei and Angelov, Plamen P},
  journal={Applied Soft Computing},
  volume={68},
  pages={53--68},
  year={2018},
  publisher={Elsevier}
}

@article{gu2020self,
  title={A self-training hierarchical prototype-based approach for semi-supervised classification},
  author={Gu, Xiaowei},
  journal={Information Sciences},
  volume={535},
  pages={204--224},
  year={2020},
  publisher={Elsevier}
}

@article{xia2017aid,
  title={{AID}: A benchmark data set for performance evaluation of aerial scene classification},
  author={Xia, Gui-Song and Hu, Jingwen and Hu, Fan and Shi, Baoguang and Bai, Xiang and Zhong, Yanfei and Zhang, Liangpei and Lu, Xiaoqiang},
  journal={IEEE Transactions on Geoscience and Remote Sensing},
  volume={55},
  number={7},
  pages={3965--3981},
  year={2017},
  publisher={IEEE}
}

@inproceedings{yang2010bag,
  title={Bag-of-visual-words and spatial extensions for land-use classification},
  author={Yang, Yi and Newsam, Shawn},
  booktitle={Proceedings of the 18th SIGSPATIAL International Conference on Advances in Geographic Information Systems},
  pages={270--279},
  year={2010}
}

@article{lu2017remote,
  title={Remote sensing scene classification by unsupervised representation learning},
  author={Lu, Xiaoqiang and Zheng, Xiangtao and Yuan, Yuan},
  journal={IEEE Transactions on Geoscience and Remote Sensing},
  volume={55},
  number={9},
  pages={5148--5157},
  year={2017},
  publisher={IEEE}
}

@article{wu2020benchmark,
  title={A benchmark data set for aircraft type recognition from remote sensing images},
  author={Wu, Zhi-Ze and Wan, Shou-Hong and Wang, Xiao-Feng and Tan, Ming and Zou, Le and Li, Xin-Lu and Chen, Yan},
  journal={Applied Soft Computing},
  volume={89},
  pages={106132},
  year={2020},
  publisher={Elsevier}
}

@article{zhang2020new,
  title={A new benchmark and an attribute-guided multilevel feature representation network for fine-grained ship classification in optical remote sensing images},
  author={Zhang, Xiaohan and Lv, Yafei and Yao, Libo and Xiong, Wei and Fu, Chunlong},
  journal={IEEE Journal of Selected Topics in Applied Earth Observations and Remote Sensing},
  volume={13},
  pages={1271--1285},
  year={2020},
  publisher={IEEE}
}

@article{di2021public,
  title={A public dataset for fine-grained ship classification in optical remote sensing images},
  author={Di, Yanghua and Jiang, Zhiguo and Zhang, Haopeng},
  journal={Remote Sensing},
  volume={13},
  number={4},
  pages={747},
  year={2021},
  publisher={MDPI}
}

@article{xiong2024cognet,
  title={Cog-Net: A cognitive network for fine-grained ship classification and retrieval in remote sensing images},
  author={Xiong, Wei and Xiong, Zhenyu and Yao, Libo and Cui, Yaqi},
  journal={IEEE Transactions on Geoscience and Remote Sensing},
  volume={62},
  note={{Art} no. 5608217},
  pages={},
  year={2024},
  publisher={IEEE}
}

@techreport{settles2009active,
  title       = {Active Learning Literature Survey},
  author      = {Burr Settles},
  year        = {2009},
  institution = {University of Wisconsin--Madison},
  number      = {1648}
}

@article{fang2017learning,
  title={Learning how to active learn: A deep reinforcement learning approach},
  author={Fang, Meng and Li, Yuan and Cohn, Trevor},
  journal={arXiv preprint arXiv:1708.02383},
  year={2017}
}

@ARTICLE{zhang2024semi,
  author={Zhang, Man and Li, Juan and Zhao, Yuxing and Wu, Ning and Li, Yue},
  journal={IEEE Transactions on Geoscience and Remote Sensing}, 
  title={Semi-Supervised {DAS} {VSP} Data Denoising Using Signal and Noise Distribution Difference}, 
  year={2024},
  volume={62},
  number={},
  note={{Art} no. 5936914},
  pages={},
}

@ARTICLE{guo2022network,
  author={Guo, Xianpeng and Hou, Biao and Ren, Bo and Ren, Zhongle and Jiao, Licheng},
  journal={IEEE Transactions on Geoscience and Remote Sensing}, 
  title={Network Pruning for Remote Sensing Images Classification Based on Interpretable {CNNs}}, 
  year={2022},
  volume={60},
  number={},
  note={{Art} no. 5605615},
  pages={},
}

@ARTICLE{meher2021interpretable,
  author={Meher, Saroj K. and Kothari, Neeta S.},
  journal={IEEE Transactions on Geoscience and Remote Sensing}, 
  title={Interpretable Rule-Based Fuzzy ELM and Domain Adaptation for Remote Sensing Image Classification}, 
  year={2021},
  volume={59},
  number={7},
  pages={5907-5919},
}

@INPROCEEDINGS{qin2025underwater,
  author={Qin, Haipeng and Chen, Xinwei and Huang, Weimin and Xu, Linlin},
  booktitle={IGARSS 2025 - 2025 IEEE International Geoscience and Remote Sensing Symposium}, 
  title={Underwater Sensing of Ship-Radiated Noise Based on Interpretable Deep Learning and Acoustic Feature Fusion}, 
  year={2025},
  volume={},
  number={},
  pages={4958-4962},
}

@INPROCEEDINGS{Möllenbrok2023active,
  author={Möllenbrok, Lars and Demir, Begüm},
  booktitle={IGARSS 2023 - 2023 IEEE International Geoscience and Remote Sensing Symposium}, 
  title={Active Learning Guided Fine-Tuning for Enhancing Self-Supervised based Multi-Label Classification of Remote Sensing Images}, 
  year={2023},
  volume={},
  number={},
  pages={4986-4989},
}

@INPROCEEDINGS{jiang2024less,
  author={Jiang, Xuemei and Scheibenreif, Linus and Borth, Damian},
  booktitle={IGARSS 2024 - 2024 IEEE International Geoscience and Remote Sensing Symposium}, 
  title={Less is More: Active Self-Supervised Learning in Remote Sensing}, 
  year={2024},
  volume={},
  number={},
  pages={7025-7030},
}

@ARTICLE{wang2022self,
  author={Wang, Yi and Albrecht, Conrad M. and Braham, Nassim Ait Ali and Mou, Lichao and Zhu, Xiao Xiang},
  journal={IEEE Geoscience and Remote Sensing Magazine}, 
  title={Self-Supervised Learning in Remote Sensing: A review}, 
  year={2022},
  volume={10},
  number={4},
  pages={213-247},
}

@article{su2018bpec,
  title={{BPEC}: Belief-peaks evidential clustering},
  author={Su, Zhi-gang and Denoeux, Thierry},
  journal={IEEE Transactions on Fuzzy Systems},
  volume={27},
  number={1},
  pages={111--123},
  year={2018},
  publisher={IEEE}
}

@ARTICLE{zhang2025uav,
  author={Zhang, Zhen and Huang, Lehao and Wang, Qingwang and Jiang, Linhuan and Qi, Yemao and Wang, Shunyuan and Shen, Tao and Tang, Bo-Hui and Gu, Yanfeng},
  journal={IEEE Journal of Selected Topics in Applied Earth Observations and Remote Sensing}, 
  title={{UAV} Hyperspectral Remote Sensing Image Classification: A Systematic Review}, 
  year={2025},
  volume={18},
  number={},
  pages={3099-3124},
}

@ARTICLE{liu2024remote,
  author={Liu, Fan and Chen, Delong and Guan, Zhangqingyun and Zhou, Xiaocong and Zhu, Jiale and Ye, Qiaolin and Fu, Liyong and Zhou, Jun},
  journal={IEEE Transactions on Geoscience and Remote Sensing}, 
  title={RemoteCLIP: A Vision Language Foundation Model for Remote Sensing}, 
  year={2024},
  volume={62},
  number={},
  note={{Art} no. 5622216},
  pages={},
}

@ARTICLE{pal2024gricnn,
  author={Pal, Sankar K. and Kumar, D. Arun and Meher, Saroj K.},
  journal={IEEE Transactions on Geoscience and Remote Sensing}, 
  title={{GrI-CNN}: Granulated Deep Learning Model With Interpretable Architecture for Remote Sensing Image Classification}, 
  year={2024},
  volume={62},
  number={},
  note={{Art} no. 4703412},
  pages={},
}

@ARTICLE{li2025copula,
  author={Li, Weiming and Wang, Xueqian and Li, Gang and Geng, Baocheng and Varshney, Pramod K.},
  journal={IEEE Transactions on Geoscience and Remote Sensing}, 
  title={A Copula-Guided In-Model Interpretable Neural Network for Change Detection in Heterogeneous Remote Sensing Images}, 
  year={2025},
  volume={63},
  number={},
  note={{Art} no. 4700817},
  pages={},
}

@ARTICLE{guo2025interpretable,
  author={Guo, Zhengxi and Hou, Biao and Guo, Xianpeng and Yang, Chen and Wu, Zitong and Ren, Bo and Jiao, Licheng},
  journal={IEEE Transactions on Geoscience and Remote Sensing}, 
  title={Interpretable Fine-Grained Aircraft Classification Network for Remote Sensing Image With Image Pair Interaction and Neural Tree}, 
  year={2025},
  volume={63},
  number={},
  note={{Art} no. 5635416},
  pages={},
}

@ARTICLE{li2023few,
  author={Li, Zhaokui and Guo, Hui and Chen, Yushi and Liu, Cuiwei and Du, Qian and Fang, Zhuoqun and Wang, Yan},
  journal={IEEE Transactions on Geoscience and Remote Sensing}, 
  title={Few-Shot Hyperspectral Image Classification With Self-Supervised Learning}, 
  year={2023},
  volume={61},
  number={},
  note={{Art} no. 5517917},
  pages={},
}

@article{DBLP6D88B9E289B257B44613EA4BE1000161,
  author = {Karen Simonyan and Andrew Zisserman},
  title = {Very Deep Convolutional Networks for Large-Scale Image Recognition},
  journal={arXiv preprint arXiv:1409.1556},
  year = {2014},
}

@inproceedings{DBLPC75AD5CBA41CAA9F7B91941B2B04ED09,
  author = {Kaiming He and Xiangyu Zhang and Shaoqing Ren and Jian Sun},
  title = {Deep Residual Learning for Image Recognition},
  booktitle={Proceedings of the IEEE Conference on Computer Vision and Pattern Recognition},         
  pages={770--778},
  year = {2016},
}

@inproceedings{DBLPF61FEBA8C8192B3C55CA33FF8FD73D91,
  author = {Gao Huang and Zhuang Liu and Kilian Q. Weinberger},
  title = {Densely Connected Convolutional Networks},
  booktitle={Proceedings of the IEEE Conference on Computer Vision and Pattern Recognition}, 
  pages={4700--4708},
  year = {2017},
}

@inproceedings{SJLP7AEEC1CF7D87180F02029414717C4E45,
  author = {Mingxing Tan and Quoc V. Le},
  title = {EfficientNet: Rethinking Model Scaling for Convolutional Neural Networks},
  booktitle={International Conference on Machine Learning}, 
  pages={6105--6114},
  year = {2019},
}

@inproceedings{20210086885 ,
  title = {Swin transformer: Hierarchical vision transformer using shifted windows},
  author = {Liu, Ze and Lin, Yutong and Cao, Yue and Hu, Han and Wei, Yixuan and Zhang, Zheng},
  booktitle={Proceedings of the IEEE/CVF International Conference on Computer Vision}, 
  pages={10012--10022},
  year = {2021},
}

@article{20200288872 ,
  title = {MobileNets: Efficient convolutional neural networks for mobile vision applications},
  author = {Howard, Andrew G. and Zhu, Menglong and Chen, Bo and Kalenichenko, Dmitry and Wang, Weijun and Weyand, Tobias},
  journal={arXiv preprint arXiv:1704.04861},
  year = {2017},
}

@article{20231213754548 ,
  title = {AN IMAGE IS WORTH 16X16 WORDS: TRANSFORMERS FOR IMAGE RECOGNITION AT SCALE},
  author = {Dosovitskiy, Alexey and Beyer, Lucas and Kolesnikov, Alexander and Weissenborn, Dirk and Zhai, Xiaohua and Unterthiner, Thomas},
  journal={arXiv preprint arXiv:2010.11929},
  year = {2020},
}

@ARTICLE{lei2021capsule,
  author={Lei, Runmin and Zhang, Chunju and Liu, Wencong and Zhang, Lei and Zhang, Xueying and Yang, Yucheng and Huang, Jianwei and Li, Zhenxuan and Zhou, Zhiyi},
  journal={IEEE Journal of Selected Topics in Applied Earth Observations and Remote Sensing}, 
  title={Hyperspectral Remote Sensing Image Classification Using Deep Convolutional Capsule Network}, 
  year={2021},
  volume={14},
  number={},
  pages={8297-8315},
}

@ARTICLE{Gavade2026FN,
  author={Gavade, Anil B. and Gavade, Priyanka A. and Dongre, Sujeetkumar and Mehta, Utkal},
  journal={IEEE Journal of Selected Topics in Applied Earth Observations and Remote Sensing}, 
  title={F-Net: A Hybrid Explainable Convolutional Neural Network for Classification of Bleached and Healthy Coral Reefs}, 
  year={2026},
  volume={19},
  number={},
  pages={16437-16455},
}

@ARTICLE{Ebrahimi2025,
  author={Ebrahimi, Saman and Kumar, Saurav},
  journal={IEEE Journal of Selected Topics in Applied Earth Observations and Remote Sensing}, 
  title={What Helps to Detect What? Explainable {AI} and Multisensor Fusion for Semantic Segmentation of Simultaneous Crop and Land Cover Land Use Delineation}, 
  year={2025},
  volume={18},
  number={},
  pages={5423-5444},
}

@ARTICLE{Oveis2023,
  author={Oveis, Amir Hosein and Giusti, Elisa and Ghio, Selenia and Meucci, Giulio and Martorella, Marco},
  journal={IEEE Journal of Selected Topics in Applied Earth Observations and Remote Sensing}, 
  title={{LIME}-Assisted Automatic Target Recognition With {SAR} Images: Toward Incremental Learning and Explainability}, 
  year={2023},
  volume={16},
  number={},
  pages={9175-9192},
}

@ARTICLE{Wang202316,
  author={Wang, Bing and Wang, Zhirui and Sun, Xian and He, Qibin and Wang, Hongqi and Fu, Kun},
  journal={IEEE Journal of Selected Topics in Applied Earth Observations and Remote Sensing}, 
  title={{TDNet}: A Novel Transductive Learning Framework With Conditional Metric Embedding for Few-Shot Remote Sensing Image Scene Classification}, 
  year={2023},
  volume={16},
  number={},
  pages={4591-4606},
}

@ARTICLE{Wuttke201811,
  author={Wuttke, Sebastian and Middelmann, Wolfgang and Stilla, Uwe},
  journal={IEEE Journal of Selected Topics in Applied Earth Observations and Remote Sensing}, 
  title={Improving the Efficiency of Land Cover Classification by Combining Segmentation, Hierarchical Clustering, and Active Learning}, 
  year={2018},
  volume={11},
  number={},
  pages={4016-4031},
}

@ARTICLE{Yang202417,
  author={Yang, Hsiuhan Lexie and Makkar, Nikhil and Laverdiere, Melanie and Rose, Amy},
  journal={IEEE Journal of Selected Topics in Applied Earth Observations and Remote Sensing}, 
  title={Boundary-Aware Adversarial Learning Domain Adaption and Active Learning for Cross-Sensor Building Extraction}, 
  year={2024},
  volume={17},
  number={},
  pages={9122-9138},
}
\end{document}